\documentclass[10pt,twocolumn,letterpaper]{article}
\usepackage[textwidth=6.875in,textheight=8.875in,top=1in,columnsep=0.3125in]{geometry}
\usepackage{times}
\usepackage[dvipsnames]{xcolor}
\usepackage{amsmath,amssymb,graphicx,booktabs}
\usepackage[hyphens]{url}
\usepackage[numbers,sort&compress]{natbib}
\usepackage[format=plain,labelformat=simple,labelsep=period,font=small,compatibility=false]{caption}
\usepackage[shortlabels,inline]{enumitem}
\setlist[itemize,enumerate]{noitemsep,leftmargin=*,topsep=0pt}
\usepackage{fontspec}
\usepackage{cuted}
\usepackage{stfloats}
\usepackage{caption}
\usepackage{colortbl}
\definecolor{eodinoRow}{RGB}{231,239,251}
\definecolor{bestCell}{RGB}{224,215,239}
\definecolor{rankCol}{RGB}{238,232,248}
\definecolor{rankBest}{RGB}{205,190,232}
\usepackage{adjustbox}
\usepackage{capt-of}
\usepackage{placeins}
\usepackage{etoolbox}
\usepackage{xcolor}


\newsavebox\fitbox
\makeatletter
\newsavebox\fitboxb
\newcommand{\fitsetscale}[1]{\sbox\fitbox{\footnotesize\setlength{\tabcolsep}{3pt}#1}%
  \ifdim\wd\fitbox>\linewidth\edef\fitscale{\strip@pt\dimexpr 1pt*\numexpr\linewidth\relax/\numexpr\wd\fitbox\relax\relax}\else\def\fitscale{1}\fi}

\makeatother
\newcommand{\fittable}[1]{\sbox\fitbox{\small #1}\ifdim\wd\fitbox>\linewidth
  \sbox\fitbox{\footnotesize\setlength{\tabcolsep}{4pt}#1}\ifdim\wd\fitbox>\linewidth
  \sbox\fitbox{\footnotesize\setlength{\tabcolsep}{2pt}#1}\ifdim\wd\fitbox>\linewidth
  \resizebox{\linewidth}{!}{\usebox\fitbox}\else\usebox\fitbox\fi\else\usebox\fitbox\fi\else\usebox\fitbox\fi}
\usepackage{bm}
\usepackage{multirow}

\definecolor{linkblue}{rgb}{0.21,0.49,0.74}
\usepackage[pagebackref,breaklinks,colorlinks,allcolors=linkblue]{hyperref}
\usepackage[capitalize]{cleveref}
\crefname{section}{Sec.}{Secs.}
\Crefname{section}{Section}{Sections}
\crefname{table}{Tab.}{Tabs.}
\Crefname{table}{Table}{Tables}
\providecommand{\tightlist}{\setlength{\itemsep}{0pt}\setlength{\parskip}{0pt}}
\makeatletter
\renewcommand\section{\@startsection{section}{1}{0pt}
  {-10pt plus -2pt minus -2pt}{7pt}{\large\bfseries}}
\font\subheadingfont=ptmb scaled 1100
\newcommand{\subheadingstyle}{\raggedright\subheadingfont\spaceskip=2.2pt\relax}
\renewcommand\subsection{\@startsection{subsection}{2}{0pt}
  {-8pt plus -2pt minus -2pt}{5pt}{\subheadingstyle}}
\renewcommand\subsubsection{\@startsection{subsubsection}{3}{0pt}
  {-6pt plus -2pt minus -2pt}{3pt}{\normalsize\bfseries}}
\renewcommand\@seccntformat[1]{\csname the#1\endcsname.\ifstrequal{#1}{subsection}{\hspace{2.2pt}}{\enspace}}
\makeatother
\renewenvironment{abstract}{\par\noindent{\large\bfseries Abstract}\par
  \vspace{5pt}\noindent\ignorespaces}{\par\vspace{7pt}}
\title{EO-DINO: Self-Distillation with No Labels for Earth Observation}
\author{Gajesh Ladhar\qquad Shashank Vasisht\qquad Bharati Khanijo\\[5pt]Prajwal S\qquad Rohit Singh}
\date{Esri R\&D Center, New Delhi, India}
\hypersetup{pdftitle={EO-DINO: Self-Distillation with No Labels for Earth Observation},pdfauthor={Gajesh Ladhar, Shashank Vasisht, Bharati Khanijo, Prajwal S, Rohit Singh}}
\makeatletter
\newcommand{\authoremail}[1]{\href{mailto:#1@esri.com}{\textcolor{black}{#1@esri.com}}}
\renewcommand{\@maketitle}{\vspace*{-28pt}\begin{center}
  {\fontsize{20}{22}\selectfont\bfseries EO-DINO: Self-Distillation with No Labels\\for Earth Observation\par}
  \vspace{12pt}{\fontsize{12}{15}\selectfont\@author\par}
  \vspace{7pt}{\normalsize\@date\par}
  \vspace{3pt}{\small \authoremail{gladhar}\quad \authoremail{svasisht}\quad
    \authoremail{bkhanijo}\quad \authoremail{ps}\quad \authoremail{rsingh}\par}
  \end{center}\vspace{6pt}}
\makeatother
\begin{document}
\maketitle
\begin{strip}
\centering
\includegraphics[width=0.85\linewidth,height=0.42\textheight,keepaspectratio]{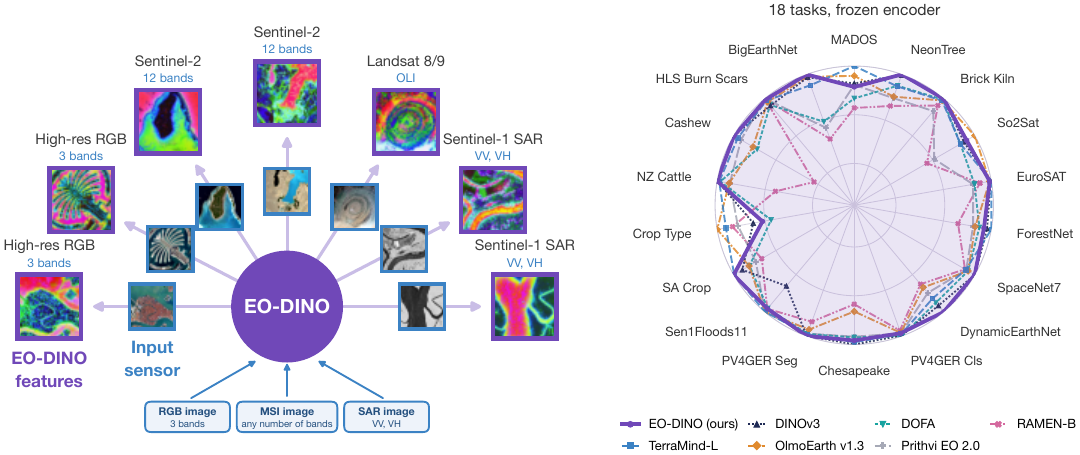}
\captionsetup{hypcap=false,skip=13pt}
\captionof{figure}{\textbf{One encoder for every sensor.} Left: inputs (inner ring) and frozen-feature PCA (outer ring); without labels, the frozen features separate water, land, and built structure and preserve object boundaries for every sensor. Right: scores relative to each task's best model (center: 50\%). Across 18 tasks, EO-DINO has the best average rank and the most first places among the evaluated models (\cref{tab:2}).
}

\captionsetup{hypcap=true}
\label{fig:1}
\par\vspace{2pt}
\end{strip}
\begin{abstract}
We introduce \textbf{EO-DINO}, an Earth observation foundation model that extends DINO-style self-distillation to optical and radar imagery through sensor-specific inputs and a shared encoder. The model combines a shared vision encoder with three lightweight sensor-specific input adapters. A wavelength-conditioned dynamic hypernetwork supports different optical band configurations when wavelengths are provided, such as Sentinel-2 and Landsat; dedicated RGB and convolutional SAR adapters process high-resolution RGB and dual-polarization radar imagery. Training follows a teacher-student framework using an exponential-moving-average teacher and augmented global and local views. Sketched Isotropic Gaussian Regularization (SIGReg) complements self-distillation by encouraging the learned image representations to follow an isotropic Gaussian distribution, while masked patch prediction preserves spatial information. Together, these objectives learn image-level and local representations without labels. Pretraining uses multispectral optical and dual-polarization SAR observations alongside sub-meter-resolution RGB imagery, without requiring paired acquisitions across sensors. Across 18 classification, segmentation, and change-detection tasks, EO-DINO achieves the best average rank among the evaluated models and leads on six tasks, supporting high-resolution RGB, multispectral, and radar inputs within one model.
\end{abstract}

\section{Introduction}\label{sec:1}

Earth observation (EO) archives grow far faster than task-specific labels, which remain expensive to produce at global scale. Self-supervised learning (SSL) turns unlabeled observations into reusable features for classification, segmentation, and other downstream tasks.

Teacher-student self-distillation is among the strongest SSL approaches: DINO-style objectives \cite{ref1,ref2,ref3} align global views, local crops, and masked patch predictions, yielding features for both image-level recognition and dense prediction. Joint-Embedding Predictive Architectures such as V-JEPA 2.1 \cite{ref4} and LeJEPA \cite{ref5} instead predict target representations in latent space; LeJEPA adds Sketched Isotropic Gaussian Regularization (SIGReg).

EO imagery complicates this: it spans high-resolution RGB, multispectral optical bands, and synthetic-aperture radar (SAR), each with distinct measurement statistics and channel structures. A fixed patch projection binds an encoder to one channel layout, reducing every source to RGB discards spectral information, and training a separate model per sensor fragments the representation and multiplies training and deployment cost.

Current foundation models each cover only part of this range. Satellite-pretrained DINOv3 \cite{ref10} learns strong dense features, but accepts only three-channel RGB, discarding the multispectral and radar signal that much of EO relies on. DOFA \cite{ref7} handles arbitrary bands through a wavelength-conditioned patch embedding, yet passes every sensor through one shared projection, and its frozen features trail RGB-native models by a wide margin \cite{ref10} . TerraMind \cite{ref20} and Prithvi EO 2.0 \cite{ref21} are tied to predefined modalities and fixed band layouts, so new sensors must be remapped or zero-filled, and both transfer poorly to high-resolution RGB. \unskip{}

We present \textbf{EO-DINO}, a self-supervised EO foundation model that aims to bring DINOv3-level features to RGB, multispectral \unskip{}, and SAR imagery (\cref{fig:1}). Three lightweight sensor-specific input adapters map high-resolution RGB, any optical band set with known center wavelengths (through DOFA\textquotesingle s dynamic patch embedding \cite{ref7}), and dual-polarization SAR into a common token space for one shared vision encoder \cite{ref6}. The encoder is trained with DINO-style self-distillation from an exponential-moving-average teacher across global and local views, iBOT-style \cite{ref3} masked patch prediction, and SIGReg. Each training batch contains a single sensor configuration, so pretraining on Sentinel-2, Sentinel-1, Landsat, and high-resolution RGB imagery requires no paired observations. \unskip{}

\begin{figure}[t]
\centering
\includegraphics[width=\linewidth,height=0.42\textheight,keepaspectratio]{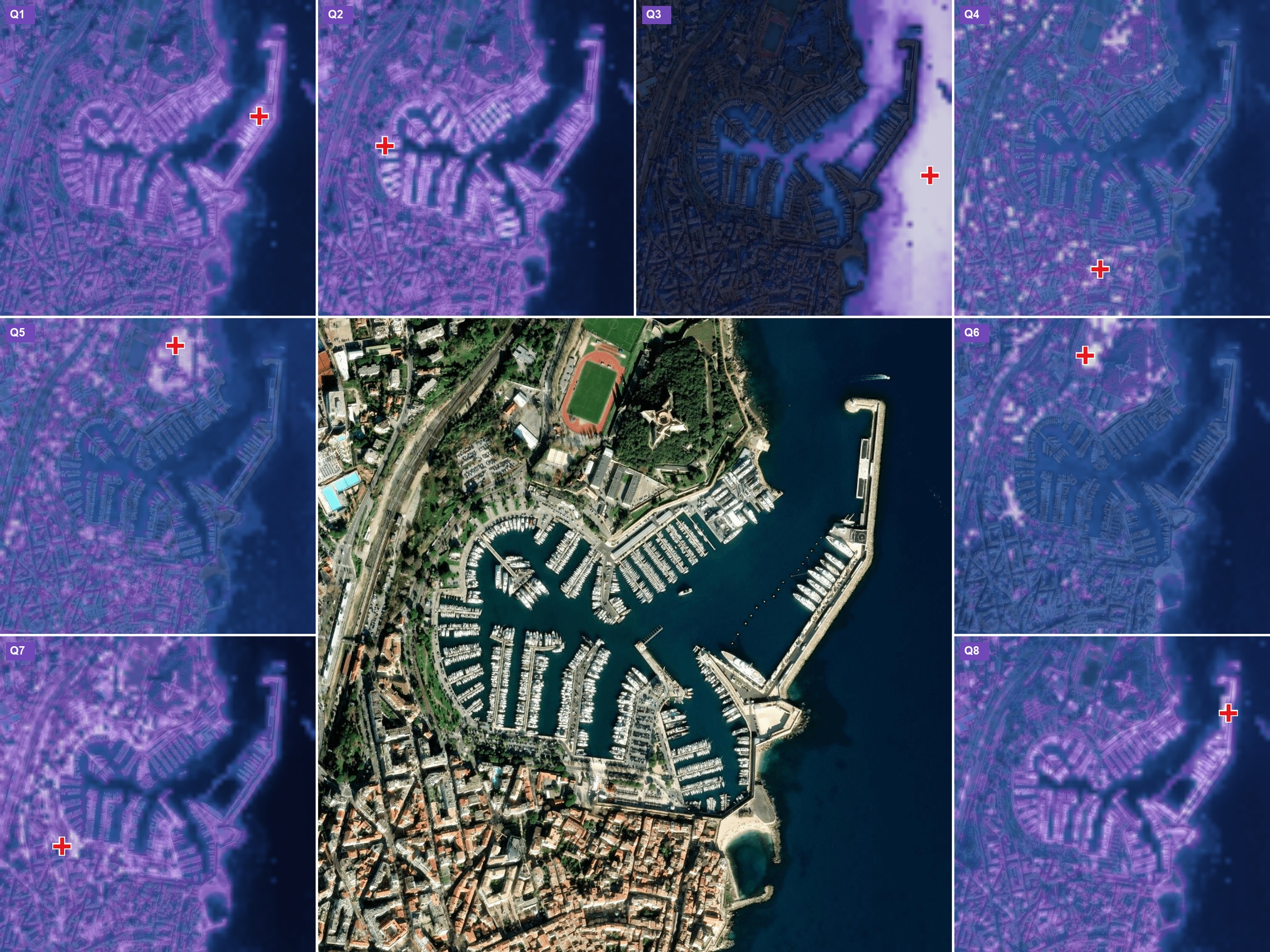}
\caption{\textbf{Dense feature similarity.} Cosine similarity between the patch marked with a red cross and all other patches of the center image (Port Vauban, France; 1024$\times$1024 input, 64$\times$64 frozen EO-DINO features); lighter is more similar. Imagery: Esri World Imagery~\cite{esriWorldImagery}.}
\label{fig:2}
\end{figure}

We evaluate the frozen encoder on 18 classification, segmentation, and change-detection tasks across standard benchmarks. EO-DINO has the best average rank across the comparison set and leads on six tasks (\cref{tab:2}). Its frozen patch features also retain dense spatial correspondence without task-specific training (\cref{fig:2}).

Our principal contributions are: (i) we extend DINO-style self-distillation to optical and radar EO imagery through sensor-specific input adapters and a shared encoder (\cref{sec:3}), where a jointly trained RGB adapter further improves multispectral segmentation (\cref{sec:5.5}); and (ii) we demonstrate its performance through frozen-encoder transfer across 18 classification, segmentation, and change-detection tasks (\cref{sec:5.1}), plus few-shot prototype matching (\cref{sec:5.2}), spectral reliance (\cref{sec:5.3}), and dense features (\cref{sec:5.4}). 

\section{Related work}\label{sec:6}

\textbf{Self-supervised visual representations.} Self-supervised methods align views with negatives (SimCLR \cite{ref31}, MoCo \cite{ref27}) or without them, via an EMA target network (BYOL \cite{ref32}) or a stop-gradient (SimSiam \cite{ref33}). DINO \cite{ref1} showed that momentum-teacher self-distillation yields semantically organized features; iBOT \cite{ref3} adds masked patch prediction, DINOv2 \cite{ref2} scales it, and DINOv3 \cite{ref10} emphasizes dense feature quality, while DenseCL \cite{ref34} and PixPro \cite{ref35} target local correspondence. Masked pretraining predicts tokens (BEiT \cite{ref36}), pixels (MAE \cite{ref37}, SimMIM \cite{ref38}), or latents (data2vec \cite{ref39}, I-JEPA \cite{ref40}, V-JEPA 2.1 \cite{ref4}). Barlow Twins \cite{ref41} and VICReg \cite{ref42} constrain second-order statistics, and SIGReg, from LeJEPA \cite{ref5}, tests random one-dimensional projections against a Gaussian target.

\textbf{Earth observation pretraining.} SeCo \cite{ref43} and geography-aware learning \cite{ref44} exploit temporal views; SatMAE \cite{ref45}, Prithvi EO 2.0 \cite{ref21}, and Presto \cite{ref46} model temporal/spectral structure. Scale-MAE \cite{ref47} and SatMAE++ \cite{ref48} encode ground scale. SEN12MS \cite{ref50}, SSL4EO-S12 \cite{ref28}, TerraMesh \cite{ref17}, and SatlasPretrain \cite{ref51} provide corpora, while CLIP \cite{ref52}, RemoteCLIP \cite{ref53}, and SatCLIP \cite{ref54} align imagery with text or location.

\textbf{Additional supervision.} CRISP \cite{ref71} aligns paired ground/aerial views; SatMIP \cite{ref72} aligns imagery with metadata captions; GeoRank \cite{ref77} regularizes features using geographical distances. EO-DINO pretraining requires no paired acquisitions, ground-image, text, or location targets.

\textbf{Reconstruction objectives.} MA3E \cite{ref70} learns rotation invariance through reconstruction, S2MAE \cite{ref83} reconstructs spatial-spectral cubes, and MAESTRO \cite{ref76} combines multimodal temporal fusion with spectral-prior target normalization. MMEarth \cite{ref49} predicts geospatial pretext targets from optical input; SIGMAE \cite{ref63} uses spectral indices. EO-DINO instead predicts teacher features through RGB, wavelength-conditioned MSI, and SAR routes.

\textbf{Flexible encoders.} DOFA \cite{ref7}, Panopticon \cite{ref30}, and Any-Optical-Model \cite{ref60} accept variable bands; RAMEN \cite{ref59} and THOR \cite{ref62} adapt resolution, and FLORO \cite{ref64} modality availability. AnySat \cite{ref79} combines JEPA with scale-adaptive encoders; HyperFree \cite{ref80} uses a spectral weight dictionary for tuning-free hyperspectral prompting. FoMo \cite{ref78} supports varied bands/modalities for forest monitoring; RS-vHeat \cite{ref74} targets efficient heat-conduction-based modeling. EO-DINO instead emphasizes dense frozen RGB/MSI/SAR features, not scale-adaptive encoding, hyperspectral prompting, forestry specialization, or a new efficient backbone.

\textbf{Multimodal learning.} CROMA \cite{ref29}, MaRS \cite{ref61}, OmniSat \cite{ref73}, and TerraFM \cite{ref66} exploit cross-modal alignment. TerraMind \cite{ref20} is any-to-any generative; SkySense \cite{ref84} combines multigranularity contrast with temporal/geographic context; RobSense \cite{ref81} aligns temporal modalities and reconstructs incomplete inputs. TerraFlow \cite{ref65}, OlmoEarth \cite{ref23}, and SpectralEarth-FM \cite{ref67} extend temporal, masked-latent, and hyperspectral learning, respectively. During pretraining, EO-DINO processes acquisitions independently rather than fusing streams or reconstructing missing modalities.

\textbf{Positioning.} Unlike multisensor pretraining with masked modeling \cite{ref82} or contrastive objectives \cite{ref75}, and metadata-supervised DINO, iBOT, and SIGReg adaptation of one dataset at a time on RGB-only Earth observation \cite{ref88}, EO-DINO needs neither labels nor metadata and learns one encoder for RGB, multispectral, and radar inputs.

\textbf{Evaluation scope.} Unlike task-focused models for SAR recognition \cite{ref68} or multimodal reasoning \cite{ref69}, we evaluate EO-DINO as a frozen encoder on GEO-Bench \cite{ref8}, PANGAEA \cite{ref85}, dense decoding \cite{ref9} and prototype matching \cite{ref55,ref56}, and use Similar-but-Different \cite{ref24} to test reliance on non-visible spectral bands.

\section{Unified Earth observation representation}\label{sec:2}

EO-DINO receives one raster observation and returns a shared representation. An optical observation may contain three RGB channels or a variable set of multispectral bands with known center wavelengths. A SAR observation contains the Sentinel-1 VV/VH polarizations and is processed by the SAR adapter. The model does not require co-located modalities to be present together and does not fuse multiple sensors in one forward pass. Instead, each observation follows the appropriate sensor adapter and is encoded into the same feature space.

For an input of height \(H\) and width \(W\), the encoder emits a grid of 1024-dimensional patch features at stride 16, together with a 1024-dimensional class token. This common interface supports global tasks through the class token. Dense tasks may use either the final-layer patch features or a multilevel representation assembled from intermediate transformer blocks. Inputs can vary in image dimensions, provided the deployed tile dimensions are multiples of 16, and can represent different physical ground resolutions without changing the shared backbone.

\section{Model}\label{sec:3}

\subsection{Overview}\label{sec:3.1}

\begin{figure*}[t]
\centering
\includegraphics[width=0.90\linewidth,height=0.38\textheight,keepaspectratio]{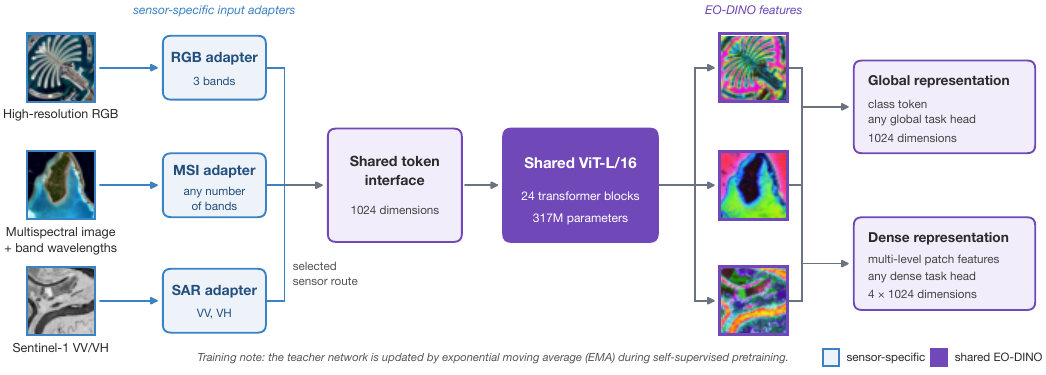}
\caption{\textbf{EO-DINO architecture.} Sensor-specific input adapters (about 14M parameters in total) map RGB, multispectral, and SAR inputs to 1024-dimensional tokens for a shared 24-block ViT-L/16. The class token serves global tasks and patch features from blocks 4, 11, 17, and 23 serve dense tasks; the backbone stays frozen during evaluation.}
\label{fig:3}
\end{figure*}

EO-DINO keeps all sensor-specific processing at the input (\cref{fig:3}). Three lightweight adapters (\crefrange{sec:3.2}{sec:3.4}; about 14M of the model\textquotesingle s 317M parameters) map RGB, multispectral, and SAR observations into a common token space, and the same shared vision encoder (\cref{sec:3.5}) and self-distillation objective (\cref{sec:3.6}) are then applied whichever adapter produced the tokens. \Cref{sec:5.5} examines the dedicated RGB adapter; SAR has its own adapter as its C-band wavelength (5.6 cm) lies far outside the optical range. \unskip{} Given an observation \(x \in \mathbb{R}^{C \times H \times W}\) and, for optical inputs, band center wavelengths \(\lambda \in \mathbb{R}^{C}\), the adapter is selected as

\begin{equation}
h(x,\lambda)=
\begin{cases}
h_{\mathrm{SAR}}(x), & \lambda_1=-1,\\
h_{\mathrm{RGB}}(x), & C=3,\ \text{RGB route},\\
h_{\mathrm{MSI}}(x,\lambda), & \text{otherwise}.
\end{cases}\label{eq:1}
\end{equation}

where the sentinel value \(\lambda_1=-1\) marks SAR inputs, whose channels have no optical wavelengths. Every adapter outputs 1024-dimensional tokens at stride 16, which are combined with a class token before entering the shared encoder. By default, tasks with several modalities use late fusion: optical inputs pass through the MSI/RGB adapter, SAR through the SAR adapter, and their features are concatenated. 

\subsection{Wavelength-conditioned multispectral adapter}\label{sec:3.2}

The multispectral adapter adopts the wavelength-conditioned dynamic patch embedding introduced by DOFA \cite{ref7}: band center wavelengths are mapped to sine--cosine descriptors, refined by a residual MLP, and processed together with learned weight and bias queries by a one-layer transformer whose outputs generate the kernel and bias of a stride-\(P\) patch convolution. A single adapter therefore accepts any set of bands with known center wavelengths; we refer to \cite{ref7} for the formulation.

EO-DINO uses this formulation with patch size \(P=16\), wavelength width \(D_\lambda=128\), and dynamic output width \(D=128\). Following DOFA\textquotesingle s implementation, the generated weights and biases are scaled by 0.01 before convolution. A channel-wise layer normalization \cite{ref12} and a \(1\times1\) projection then map the intermediate representation \(z_{\mathrm{MSI}}\) to the shared 1024-dimensional encoder width: \unskip{}

\begin{equation}
h_{\mathrm{MSI}}(X,\lambda)=
\operatorname{Conv}_{1,1}^{128\rightarrow1024}
\left(\operatorname{LN}_{128}(z_{\mathrm{MSI}})\right).\label{eq:2}
\end{equation}

\subsection{RGB adapter}\label{sec:3.3}

High-resolution RGB imagery is processed by a standard non-overlapping patch projection as in ViT \cite{ref6}:

\begin{equation}
h_{\mathrm{RGB}}(x)=\operatorname{Conv}_{16,16}^{3\rightarrow1024}(x).\label{eq:3}
\end{equation}

RGB imagery needs no wavelength conditioning, so a fixed projection is used. It contains about 0.8M parameters.

\subsection{SAR adapter}\label{sec:3.4}

Sentinel-1 VV/VH measurements have no optical wavelengths and exhibit local texture and speckle characteristics distinct from optical imagery. The SAR adapter uses two stride-one convolutional blocks before patchification:

\begin{equation}
u_1=\operatorname{GELU}(\operatorname{LN}(\operatorname{Conv}_{3,3}^{2\rightarrow16}(x))),\label{eq:4}
\end{equation}

\begin{equation}
u_2=\operatorname{GELU}(\operatorname{LN}(\operatorname{Conv}_{3,3}^{16\rightarrow32}(u_1))),\label{eq:5}
\end{equation}

\begin{equation}
h_{\mathrm{SAR}}(x)=\operatorname{Conv}_{16,16}^{32\rightarrow1024}(u_2).\label{eq:6}
\end{equation}

Layer normalization is used instead of running-statistic normalization, keeping the student and EMA teacher paths consistent. The SAR adapter contains about 8M parameters.

\subsection{Shared transformer encoder}\label{sec:3.5}

All sensor adapters feed a common ViT-L/16 encoder based on the Vision Transformer architecture \cite{ref6}. The encoder has 24 transformer blocks, width 1024, 16 attention heads, and an MLP hidden width of 4096. It uses rotary positional embeddings (RoPE) \cite{ref15}, one class token, and one mask token. The mask token is a learned embedding that replaces masked patch embeddings in the student\textquotesingle s global views during iBOT-style masked prediction (\cref{sec:3.6}), so the sequence length is unchanged; it is unused at inference. The full backbone has about 317M parameters: about 302M in the shared encoder and about 5M, 0.8M, and 8M in the multispectral, RGB, and SAR adapters.

For global tasks, we use the normalized final class token \(z_{\mathrm{cls}} \in \mathbb{R}^{1024}\). For dense tasks, the model can expose either the normalized final-layer patch features, giving a 1024-dimensional descriptor per patch, or normalized patch features from blocks 4, 11, 17, and 23. Concatenating the four levels gives a 4096-dimensional descriptor per patch; this multilevel representation is used by the DPT evaluation in \cref{sec:5.1}.

\subsection{Self-supervised training}\label{sec:3.6}

EO-DINO follows the DINO-family self-supervised recipe \cite{ref1,ref2}: an image-level DINO objective on class tokens is combined with an iBOT-style masked patch objective \cite{ref3}, using dedicated projection heads and balanced teacher assignments. The student learns from multiple augmented views, while an exponential-moving-average teacher provides targets for the global views. EO-DINO retains this DINO-style class-token self-distillation and patch-level masked prediction, and adds SIGReg \cite{ref5} as a distributional regularizer for the projected class-token representations.

\paragraph{Student and teacher networks.}\label{sec:3.6.1}
Training maintains a student backbone \(f_s\) and teacher backbone \(f_t\), each paired with separate image-level and patch-level projection heads. The teacher receives only unmasked global crops. The student receives masked global crops and unmasked local crops. After each optimizer update, teacher parameters \(\theta_t\) are updated from student parameters \(\theta_s\) using exponential moving averaging:

\begin{equation}
\theta_t \leftarrow m\theta_t+(1-m)\theta_s,\label{eq:7}
\end{equation}

with \(m=0.998\). The update covers the backbone and both projection heads.

\paragraph{Multi-crop views and masking.}\label{sec:3.6.2}
Following the multi-crop strategy used in SwAV \cite{ref16} and DINO \cite{ref1}, we generate two global crops of \(224\times224\) pixels and six local crops of \(96\times96\) pixels from each source image. Global and local crop areas are sampled from 32--100\% and 5--32\% of the source image area, respectively. Crop aspect ratios are sampled from \([3/4,4/3]\), followed by bilinear resizing. For temporal records, one frame is selected before generating the views.

Each global crop contains a \(14\times14\) grid of patch tokens. Across each batch, we mask 50\% of the student\textquotesingle s global views. Within these selected views, approximately 10--50\% of patches are masked, with the masked fractions assigned using evenly spaced values within this range. Masks combine randomly positioned, axis-aligned rectangular blocks of varying sizes. Block aspect ratios are sampled log-uniformly from \([0.3,1/0.3]\), producing square, wide, and tall blocks.

The student processes all global views, both masked and unmasked, and all six unmasked local views. Because masked patches are replaced by the mask token (\cref{sec:3.5}), the class token of a masked global view is also computed from the masked input. The same global forward pass supplies class tokens for the DINO objective and patch tokens at masked positions for the iBOT objective. The teacher processes only the two global views, always without masking.

\paragraph{Self-distillation objectives.}\label{sec:3.6.3}
EO-DINO uses the image-level loss of DINO \cite{ref1} and the masked image modeling loss of iBOT \cite{ref3}. Let \(h_s\) and \(h_t\) denote the student and teacher projection heads. For a view \(v\), the student and teacher prototype distributions are

\begin{gather}
p_s(v)=\operatorname{softmax}\!\left(\frac{h_s(f_s(v))}{\tau_s}\right),\label{eq:8} \\
p_t(v)=\operatorname{SK}\!\left(\frac{h_t(f_t(v))}{\tau_t}\right),\label{eq:9}
\end{gather}

where \(\operatorname{SK}\) denotes three Sinkhorn-Knopp balancing iterations across the teacher batch, following SwAV \cite{ref16} and DINOv2 \cite{ref2}; \(\tau_s=0.1\) and \(\tau_t=0.055\). With \(\mathcal{G}=\{g_1,g_2\}\) the global crops seen by the teacher and \(\mathcal{V}=\mathcal{G}\cup\{\ell_1,\ldots,\ell_6\}\) all views seen by the student, the class-token loss is

\begin{gather}
\mathcal{L}_{\mathrm{DINO}}=\sum_{g\in\mathcal{G}}\sum_{\substack{v\in\mathcal{V}\\v\neq g}}H\!\left(p_t^{\mathrm{cls}}(g),p_s^{\mathrm{cls}}(v)\right),\label{eq:10} \\
H(a,b)=-a^\top\log b,\label{eq:11}
\end{gather}

averaged over its 14 terms: two cross-global terms and twelve global-to-local terms. With \(\mathbf{u}\) an unmasked global view, \(\widehat{\mathbf{u}}\) its masked student view, and \(m_i\in\{0,1\}\) marking masked patches, the patch-level loss is

\begin{equation}
\mathcal{L}_{\mathrm{MIM}}=-\sum_{i=1}^{N}m_i\,P_{\theta'}^{\mathrm{patch}}(\mathbf{u}_i)^\top\log P_{\theta}^{\mathrm{patch}}(\widehat{\mathbf{u}}_i),\label{eq:12}
\end{equation}

where \(P_{\theta'}^{\mathrm{patch}}\) is the teacher (online tokenizer) distribution and \(P_{\theta}^{\mathrm{patch}}\) the student distribution; it is averaged over masked positions and samples. Both projection heads use an MLP with dimensions \(1024\rightarrow2048\rightarrow2048\rightarrow256\), followed by L2 normalization and a weight-normalized prototype layer with 8192 image-level or 2048 patch-level outputs.

\paragraph{SIGReg \unskip{}.}\label{sec:3.6.6}
EO-DINO adopts SIGReg \unskip{} from LeJEPA \cite{ref5}. SIGReg encourages the embedding distribution toward an isotropic Gaussian by matching its random one-dimensional projections to a standard Gaussian: over a set of random unit directions, it averages the Epps--Pulley statistic between the empirical characteristic function of each projected sample and that of the standard Gaussian \cite{ref5}. EO-DINO applies this statistic to a learned 1024-dimensional projection of the class tokens. Its numerical approximation samples 256 unit directions and evaluates the symmetric integral with a 17-knot trapezoidal rule over \(t\in[0,3]\). The final regularizer sums the statistics computed from global and local views, \(\mathcal{L}_{\mathrm{SIGReg}}=\mathcal{L}_{\mathrm{SIGReg}}^{\mathrm{global}}+\mathcal{L}_{\mathrm{SIGReg}}^{\mathrm{local}}\).

\paragraph{Total objective.}\label{sec:3.6.7}
The configured training objective is

\begin{equation}
\mathcal{L}=
\mathcal{L}_{\mathrm{DINO}}+
1.5\mathcal{L}_{\mathrm{MIM}}+
0.03\mathcal{L}_{\mathrm{SIGReg}}.\label{eq:13}
\end{equation}

\begin{table*}[b]
\centering
\captionsetup{skip=3pt}
\caption{\textbf{Frozen-encoder downstream results (\%).} \unskip{} Top-1 accuracy (micro mAP for BigEarthNet) or mIoU. EO-DINO uses its routed adapter: RGB for three-channel inputs, MSI for multispectral, optical-SAR fusion for radar (\cref{tab:3}). Avg. rank: mean rank over the 18 tasks (lower the better). Best: bold, shaded; second-best: underlined. 
}
\label{tab:2}
\begingroup
\footnotesize
\setlength{\tabcolsep}{1.7pt}
\renewcommand{\arraystretch}{1.22}
\begin{tabular*}{\linewidth}{@{\extracolsep{\fill}}l*{18}{c}!{\hspace{4pt}}c@{}}
\toprule
 & \multicolumn{6}{c}{Classification} & \multicolumn{11}{c}{Segmentation} & CD &  \\
\cmidrule(lr){2-7}\cmidrule(lr){8-18}\cmidrule(lr){19-19}
Model & \makebox[0pt][r]{\raisebox{\depth}{\rotatebox{-40}{\strut BigEarthNet}}\hspace{-4pt}} & \makebox[0pt][r]{\raisebox{\depth}{\rotatebox{-40}{\strut Brick Kiln}}\hspace{-4pt}} & \makebox[0pt][r]{\raisebox{\depth}{\rotatebox{-40}{\strut EuroSAT}}\hspace{-4pt}} & \makebox[0pt][r]{\raisebox{\depth}{\rotatebox{-40}{\strut ForestNet}}\hspace{-4pt}} & \makebox[0pt][r]{\raisebox{\depth}{\rotatebox{-40}{\strut PV4GER-C}}\hspace{-4pt}} & \makebox[0pt][r]{\raisebox{\depth}{\rotatebox{-40}{\strut So2Sat}}\hspace{-4pt}} & \makebox[0pt][r]{\raisebox{\depth}{\rotatebox{-40}{\strut NeonTree}}\hspace{-4pt}} & \makebox[0pt][r]{\raisebox{\depth}{\rotatebox{-40}{\strut NZ Cattle}}\hspace{-4pt}} & \makebox[0pt][r]{\raisebox{\depth}{\rotatebox{-40}{\strut Cashew}}\hspace{-4pt}} & \makebox[0pt][r]{\raisebox{\depth}{\rotatebox{-40}{\strut SA Crop}}\hspace{-4pt}} & \makebox[0pt][r]{\raisebox{\depth}{\rotatebox{-40}{\strut Chesapeake}}\hspace{-4pt}} & \makebox[0pt][r]{\raisebox{\depth}{\rotatebox{-40}{\strut PV4GER-S}}\hspace{-4pt}} & \makebox[0pt][r]{\raisebox{\depth}{\rotatebox{-40}{\strut HLS Burn}}\hspace{-4pt}} & \makebox[0pt][r]{\raisebox{\depth}{\rotatebox{-40}{\strut Sen1Floods11}}\hspace{-4pt}} & \makebox[0pt][r]{\raisebox{\depth}{\rotatebox{-40}{\strut MADOS}}\hspace{-4pt}} & \makebox[0pt][r]{\raisebox{\depth}{\rotatebox{-40}{\strut CropType}}\hspace{-4pt}} & \makebox[0pt][r]{\raisebox{\depth}{\rotatebox{-40}{\strut DynEarthNet}}\hspace{-4pt}} & \makebox[0pt][r]{\raisebox{\depth}{\rotatebox{-40}{\strut SpaceNet7}}\hspace{-4pt}} & \cellcolor{rankCol}\textbf{Avg.\ rank} \\
\midrule
\rowcolor{eodinoRow}
\textbf{EO-DINO (ours)} & \cellcolor{bestCell}\textbf{73.81} & \underline{96.90} & 94.70 & 52.60 & 95.00 & \underline{59.00} & \cellcolor{bestCell}\textbf{64.65} & \cellcolor{bestCell}\textbf{84.63} & \underline{94.10} & \cellcolor{bestCell}\textbf{40.51} & 75.10 & \cellcolor{bestCell}\textbf{96.10} & 83.92 & 88.56 & 62.92 & 45.43 & \cellcolor{bestCell}\textbf{43.15} & \underline{62.49}  & \cellcolor{bestCell}\textbf{2.6} \\
DINOv3 & 72.67 & \cellcolor{bestCell}\textbf{97.00} & \underline{95.10} & \underline{53.50} & \underline{96.20} & 58.00 & \underline{64.40} & \underline{84.55} & \cellcolor{bestCell}\textbf{94.30} & 38.43 & \cellcolor{bestCell}\textbf{76.66} & \underline{96.00} & 80.51 & 74.78 & 64.19 & 48.28 & \underline{41.33} & \cellcolor{bestCell}\textbf{63.53} & \cellcolor{rankCol}\underline{2.7} \\
TerraMind-L & 69.46 & 95.70 & \cellcolor{bestCell}\textbf{95.50} & \cellcolor{bestCell}\textbf{54.70} & 95.50 & 56.70 & 60.39 & 83.70 & 92.00 & \underline{40.39} & \underline{75.80} & 95.14 & 83.37 & 90.38 & \cellcolor{bestCell}\textbf{70.48} & \underline{56.76} & 39.30 & 60.14 & \cellcolor{rankCol}3.1 \\
OlmoEarth v1.3 & \underline{72.84} & 95.80 & 94.70 & 50.10 & 94.80 & \cellcolor{bestCell}\textbf{62.00} & 56.77 & 79.29 & 83.49 & 36.81 & 63.68 & 92.73 & 82.62 & \underline{90.41} & \underline{66.92} & \cellcolor{bestCell}\textbf{59.47} & 36.08 & 61.01 & \cellcolor{rankCol}4.0 \\
DOFA & 54.77 & 96.30 & 87.10 & 51.30 & \cellcolor{bestCell}\textbf{96.50} & 56.70 & 60.65 & 83.22 & 81.20 & 36.70 & 73.90 & 94.98 & 80.89 & 88.35 & 58.78 & 42.74 & 40.47 & 61.00 & \cellcolor{rankCol}4.5 \\
Prithvi EO 2.0 & 52.31 & 88.90 & 86.40 & 49.50 & 95.10 & 47.10 & 56.30 & 79.04 & 90.20 & 35.17 & 73.60 & 94.80 & \cellcolor{bestCell}\textbf{84.49} & \cellcolor{bestCell}\textbf{90.46} & 63.66 & 53.05 & 37.66 & 60.29 & \cellcolor{rankCol}4.9 \\
RAMEN-B & 47.80 & 92.50 & 89.80 & 45.20 & 93.60 & 44.40 & 53.51 & 58.94 & 49.41 & 33.76 & 60.84 & 88.57 & \underline{83.99} & 88.61 & 55.31 & 54.71 & 35.15 & 59.83 & \cellcolor{rankCol}6.2 \\
\bottomrule
\end{tabular*}
\endgroup
\vspace{2pt}
\captionof{table}{\textbf{EO-DINO results by input adapter.} RGB uses visible bands; MSI uses all optical bands. SAR denotes optical-SAR fusion; dashes indicate no separate result. Higher displayed scores are in bold.
\unskip{}
\unskip{}}
\label{tab:3}\label{tab:heads}
\begingroup
\footnotesize
\setlength{\tabcolsep}{1.7pt}
\renewcommand{\arraystretch}{1.22}
\begin{tabular*}{\linewidth}{@{\extracolsep{\fill}}l*{18}{c}@{}}
\toprule
 & \multicolumn{6}{c}{Classification} & \multicolumn{11}{c}{Segmentation} & CD \\
\cmidrule(lr){2-7}\cmidrule(lr){8-18}\cmidrule(lr){19-19}
Adapter & \makebox[0pt][r]{\raisebox{\depth}{\rotatebox{-40}{\strut BigEarthNet}}\hspace{-4pt}} & \makebox[0pt][r]{\raisebox{\depth}{\rotatebox{-40}{\strut Brick Kiln}}\hspace{-4pt}} & \makebox[0pt][r]{\raisebox{\depth}{\rotatebox{-40}{\strut EuroSAT}}\hspace{-4pt}} & \makebox[0pt][r]{\raisebox{\depth}{\rotatebox{-40}{\strut ForestNet}}\hspace{-4pt}} & \makebox[0pt][r]{\raisebox{\depth}{\rotatebox{-40}{\strut PV4GER-C}}\hspace{-4pt}} & \makebox[0pt][r]{\raisebox{\depth}{\rotatebox{-40}{\strut So2Sat}}\hspace{-4pt}} & \makebox[0pt][r]{\raisebox{\depth}{\rotatebox{-40}{\strut NeonTree}}\hspace{-4pt}} & \makebox[0pt][r]{\raisebox{\depth}{\rotatebox{-40}{\strut NZ Cattle}}\hspace{-4pt}} & \makebox[0pt][r]{\raisebox{\depth}{\rotatebox{-40}{\strut Cashew}}\hspace{-4pt}} & \makebox[0pt][r]{\raisebox{\depth}{\rotatebox{-40}{\strut SA Crop}}\hspace{-4pt}} & \makebox[0pt][r]{\raisebox{\depth}{\rotatebox{-40}{\strut Chesapeake}}\hspace{-4pt}} & \makebox[0pt][r]{\raisebox{\depth}{\rotatebox{-40}{\strut PV4GER-S}}\hspace{-4pt}} & \makebox[0pt][r]{\raisebox{\depth}{\rotatebox{-40}{\strut HLS Burn}}\hspace{-4pt}} & \makebox[0pt][r]{\raisebox{\depth}{\rotatebox{-40}{\strut Sen1Floods11}}\hspace{-4pt}} & \makebox[0pt][r]{\raisebox{\depth}{\rotatebox{-40}{\strut MADOS}}\hspace{-4pt}} & \makebox[0pt][r]{\raisebox{\depth}{\rotatebox{-40}{\strut CropType}}\hspace{-4pt}} & \makebox[0pt][r]{\raisebox{\depth}{\rotatebox{-40}{\strut DynEarthNet}}\hspace{-4pt}} & \makebox[0pt][r]{\raisebox{\depth}{\rotatebox{-40}{\strut SpaceNet7}}\hspace{-4pt}} \\
\midrule
EO-DINO (default) & \textbf{73.81} & \textbf{96.90} & 94.70 & 52.60 & 95.00 & \textbf{59.00} & \textbf{64.65} & \textbf{84.63} & \textbf{94.10} & \textbf{40.51} & 75.10 & \textbf{96.10} & \textbf{83.92} & 88.56 & 62.92 & 45.43 & \textbf{43.15} & 62.49 \\
RGB adapter & 72.95 & 96.70 & \textbf{97.00} & \textbf{56.40} & 95.00 & 56.92 & \textbf{64.65} & \textbf{84.63} & \textbf{94.10} & 38.40 & \textbf{76.44} & \textbf{96.10} & 81.34 & 79.51 & \textbf{66.99} & \textbf{49.60} & 39.15 & \textbf{63.49} \\
MSI adapter & \textbf{73.81} & \textbf{96.90} & 94.70 & 52.60 & \textbf{96.00} & 56.20 & 63.05 & 83.53 & \textbf{94.10} & \textbf{40.51} & 75.10 & 95.41 & \textbf{83.92} & \textbf{89.10} & 62.92 & 45.69 & \textbf{43.15} & 62.49 \\
SAR adapter & -- & -- & -- & -- & -- & \textbf{59.00} & -- & -- & -- & -- & -- & -- & -- & 88.56 & -- & 45.43 & -- & -- \\
\bottomrule
\end{tabular*}
\endgroup
\end{table*}

\section{Data engine and pretraining data}\label{sec:4}

\subsection{Data sampling and preprocessing}\label{sec:4.1}

We use TerraMesh \cite{ref17} sampling points as geographic anchors and fetch Sentinel-2, Sentinel-1, Landsat, and high-resolution RGB \unskip{} observations at each location (Supplementary \cref{fig:8}), covering the globe with co-located sensors. Each training batch still contains a single sensor configuration and activates one input adapter, with the sensor drawn per step as Sentinel-2 (20\%), Landsat (20\%), Sentinel-1 (20\%), or high-resolution RGB (40\%). Pretraining uses Sentinel-2 (12 bands, \textasciitilde10 TB), Landsat-8/9 (7 OLI bands, \textasciitilde500 GB), high-resolution RGB (\textasciitilde2 TB), and Sentinel-1 VV/VH (\textasciitilde3 TB) archives. Sentinel-2 uses its twelve bands (B1--B12 without B10) and Landsat-8/9 seven OLI bands (coastal, blue, green, red, NIR, SWIR1, SWIR2; 443--2200 nm), each with its center wavelengths and standardized per band with dataset-level statistics, \(x'_b=(x_b-\mu_b)/(\sigma_b+10^{-6})\). High-resolution RGB is scaled to \([0,1]\) and normalized with ImageNet \cite{ref18} channel statistics, and Sentinel-1 provides VV and VH backscatter in decibels.

\subsection{Optimization}\label{sec:4.2}

EO-DINO was trained for approximately five million iterations on NVIDIA H100 GPUs with FP16 mixed precision and an effective batch size of 170, using AdamW \cite{ref19} with weight decay 0.04, and gradient clipping at 3; crop, masking, temperature, prototype, and loss-weight settings are given in \cref{sec:3.6}.

\begin{figure*}[t]
\centering
\captionof{table}{\textbf{Few-shot pooled AP (\%).} (a) NWPU VHR-10 RGB; (b) SatlasPretrain Sentinel-1 SAR / Sentinel-2 MSI; Prithvi EO 2.0 is optical-only (MSI shown).}\label{tab:4}
\vspace{0pt}
\begin{minipage}[t]{0.15\textwidth}\centering\vspace{0pt}
\includegraphics[width=\linewidth]{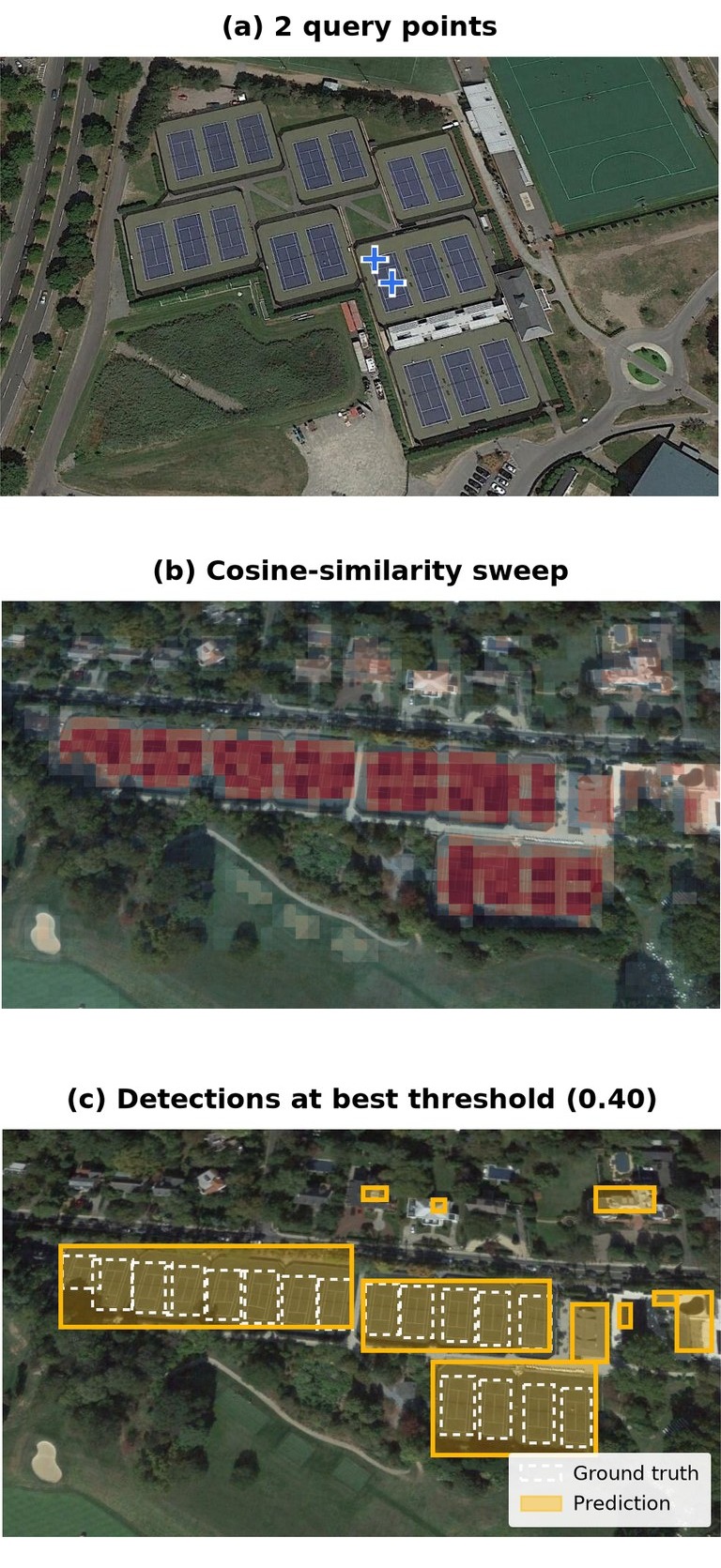}\par

\captionsetup{justification=raggedright,singlelinecheck=false}\captionof{figure}{\textbf{Few-shot prototype matching.} Optical examples: (a) query points, (b) similarity, and (c) detections.}\label{fig:10}
\end{minipage}\hfill\begin{minipage}[t]{0.83\textwidth}\centering\footnotesize\vspace{0pt}
\renewcommand{\arraystretch}{0.88}\setlength{\tabcolsep}{1pt}
\begin{tabular*}{\linewidth}{@{\extracolsep{\fill}}lccccccc@{}}
\toprule
\textbf{\shortstack[l]{(a) High Resolution\\RGB}} & \textbf{EO-DINO} & \textbf{DINOv3} & \textbf{DOFA ViT-L} & \textbf{TerraMind-L} & \textbf{Prithvi EO 2.0} & \textbf{OlmoEarth v1.3} & \textbf{RAMEN-B} \\
\midrule
Harbor & 66.6 & \textbf{68.5} & 47.7 & 37.9 & 37.8 & 32.4 & 42.9 \\
Ship & \textbf{48.1} & 42.0 & 28.3 & 12.9 & 10.3 & 5.8 & 17.2 \\
Baseball diamond & \textbf{56.4} & 49.1 & 28.8 & 8.2 & 9.4 & 5.1 & 23.2 \\
Storage tank & 58.8 & 73.1 & \textbf{76.4} & 38.0 & 31.0 & 27.3 & 41.6 \\
Tennis court & \textbf{50.5} & 48.5 & 41.2 & 25.0 & 16.4 & 16.6 & 10.9 \\
Airplane & 46.6 & 45.1 & \textbf{63.6} & 21.1 & 25.3 & 15.2 & 19.6 \\
Basketball court & \textbf{42.6} & 36.7 & 8.7 & 9.0 & 14.6 & 7.5 & 6.2 \\
Ground track field & 42.4 & \textbf{48.9} & 27.4 & 20.8 & 21.2 & 19.5 & 16.6 \\
Bridge & 19.8 & \textbf{29.1} & 15.9 & 8.6 & 7.8 & 8.3 & 9.9 \\
Vehicle & 19.1 & \textbf{25.3} & 13.9 & 8.1 & 7.3 & 6.3 & 8.4 \\
\textbf{Mean (10 classes)} & 45.1 & \textbf{46.6} & 35.2 & 18.9 & 18.1 & 14.4 & 19.6 \\
\end{tabular*}\par\vspace{3pt}
\begin{tabular*}{\linewidth}{@{\extracolsep{\fill}}l@{\extracolsep{\fill}}r@{\extracolsep{0pt}\,/\,}l@{\extracolsep{\fill}}r@{\extracolsep{0pt}\,/\,}l@{\extracolsep{\fill}}r@{\extracolsep{0pt}\,/\,}l@{\extracolsep{\fill}}r@{\extracolsep{0pt}\,/\,}l@{\extracolsep{\fill}}r@{\extracolsep{0pt}\,/\,}l@{\extracolsep{\fill}}c@{}}
\toprule
\textbf{(b) SAR / Multispectral} & \multicolumn{2}{c}{\textbf{EO-DINO}} & \multicolumn{2}{c}{\textbf{TerraMind-L}} & \multicolumn{2}{c}{\textbf{DOFA ViT-L}} & \multicolumn{2}{c}{\textbf{RAMEN-B}} & \multicolumn{2}{c}{\textbf{OlmoEarth v1.3}} & \textbf{Prithvi EO 2.0} \\
\midrule
Cropland & 45.85 & \textbf{52.39} & 47.0 & 45.14 & 44.6 & 41.38 & 40.7 & 43.14 & \textbf{48.53} & 49.77 & 46.64 \\
Ski resort & 32.87 & 34.76 & 31.8 & 34.60 & \textbf{33.9} & 30.60 & 31.8 & 32.77 & 33.78 & \textbf{35.37} & 34.48 \\
Power plant & \textbf{10.44} & \textbf{9.81} & 5.6 & 6.41 & 8.1 & 7.75 & 5.1 & 7.19 & 9.07 & 9.27 & 6.76 \\
Airport & \textbf{16.16} & \textbf{22.01} & 13.4 & 13.76 & 12.6 & 18.32 & 13.5 & 16.05 & 13.22 & 14.19 & 14.76 \\
Quarry & \textbf{7.55} & 7.46 & 5.6 & 6.43 & 5.8 & \textbf{7.93} & 6.1 & 5.41 & 6.91 & 7.33 & 5.74 \\
Landfill & \textbf{3.44} & \textbf{5.12} & 2.7 & 3.05 & 2.8 & 4.24 & 2.8 & 2.54 & 3.25 & 3.39 & 2.68 \\
Theme park & \textbf{3.26} & \textbf{3.95} & 2.7 & 2.76 & 2.6 & 3.46 & 2.8 & 2.99 & 3.07 & 3.57 & 2.87 \\
Solar farm & 4.25 & 12.38 & 4.2 & 8.83 & 4.2 & 5.56 & 4.0 & 9.53 & \textbf{5.08} & \textbf{16.82} & 5.53 \\
Airstrip & 1.62 & 1.99 & 1.8 & \textbf{2.06} & 1.6 & 1.73 & 1.8 & 1.87 & \textbf{1.94} & 2.02 & 1.88 \\
\textbf{Mean} & \textbf{13.94} & \textbf{16.65} & 12.8 & 13.67 & 12.9 & 13.44 & 12.1 & 13.50 & 13.87 & 15.75 & 13.48 \\
\bottomrule
\end{tabular*}
\end{minipage}
\end{figure*}

\section{Experiments}\label{sec:5}

We evaluate frozen representations through downstream prediction (\cref{sec:5.1}), few-shot object localization without parameter updates (\cref{sec:5.2}), spectral discrimination (\cref{sec:5.3}), and dense features across sensors (\cref{sec:5.4}).

\subsection{Downstream evaluation}\label{sec:5.1}

We evaluate 18 classification, segmentation, and change-detection tasks: the first twelve in \cref{tab:2} are from GEO-Bench \cite{ref8}, and the remaining six from PANGAEA \cite{ref85}.
The selected downstream tasks span a wide range of application domains, sensor types, and spatial resolutions, drawing on imagery from diverse regions around the world.
Encoders remain frozen; only the downstream predictors are trained. We compare against DOFA ViT-L \cite{ref7}, TerraMind-L \cite{ref20}, Prithvi EO 2.0 \cite{ref21}, DINOv3 \cite{ref10}, OlmoEarth v1.3-Base \cite{ref23}, and RAMEN-B \cite{ref59}.

Classification uses linear probes on global features; segmentation uses DPT \cite{ref9} for GEO-Bench (40,000 iterations) or UPerNet \cite{ref86} for PANGAEA (80 epochs). CropTypeMapping and DynamicEarthNet aggregate six frames with L-TAE \cite{ref87}; SpaceNet7 uses a two-date Siamese UPerNet decoder. Model variants, inputs, and further settings are in Supplementary \cref{sec:C}.

With the adapter selected by its input routing, EO-DINO has the best average rank (2.6) and the most first places (six of 18; \cref{tab:2}). Although MSI outperforms optical-SAR on Sen1Floods11 and CropTypeMapping tasks (\cref{tab:3}), they differ by less than one standard deviation  (Supplementary \cref{sec:D}). 

\subsection{Emergent few-shot properties}\label{sec:5.2}

We test whether frozen features localize objects from a handful of examples without training, in RGB, SAR, and multispectral settings (\cref{fig:10}; \cref{tab:4}). For each class, the prototype averages the L2-normalized patch embeddings at the centroid and one interior point of 10\% of its instances. Scenes are tiled into \(224\times224\) patches with 32-pixel overlap; we rank patches of the evaluated scenes by cosine similarity and report pooled average precision (AP) against rasterized instance boxes, without a detection threshold. Satlas support scenes remain in evaluation.

The optical setting uses the 650-scene positive subset of NWPU VHR-10 \cite{ref22}, with ten classes, through EO-DINO\textquotesingle s RGB adapter. Baselines are DINOv3 \cite{ref10}, DOFA ViT-L \cite{ref7}, TerraMind-L \cite{ref20}, Prithvi EO 2.0 \cite{ref21}, OlmoEarth v1.3-Base \cite{ref23}, and RAMEN-B \cite{ref59}; multispectral models receive RGB in the corresponding slots and zero-filled remaining bands. EO-DINO is competitive with DINOv3 (45.1 versus 46.6 mean AP) and ahead of the other models (\cref{tab:4}(a)). It wins four classes; DINOv3 and DOFA ViT-L lead the rest.

The radar setting uses SatlasPretrain \cite{ref51} labels for nine large-object classes whose median box spans at least two patches, paired with Sentinel-1 RTC VV/VH backscatter in dB for each \(512\times512\) tile. EO-DINO has the highest mean AP (13.94) and leads airport, power plant, quarry, landfill, and theme park (\cref{tab:4}(b)).

The multispectral setting uses Sentinel-2 L2A at the same 3,215 tile locations, with the support points and scoring labels of the matched EO-DINO/OlmoEarth SAR evaluation. Prithvi EO 2.0 uses six supported bands; the other models use twelve. EO-DINO leads with 16.65 mean AP versus 15.75 for OlmoEarth (\cref{tab:4}(b)).

\begin{figure*}[t]
\centering
\begin{minipage}[t]{0.655\textwidth}\vspace{0pt}\centering
\captionof{table}{\textbf{Similar-but-Different accuracy.} Hard clusters require every patch correct. All 12 uses all Sentinel-2 bands; RGB-only models repeat RGB scores. Average is the unweighted mean of RGB and All 12 accuracy.}
\label{tab:6}\label{tab:7}
\footnotesize\setlength{\tabcolsep}{3pt}
\renewcommand{\arraystretch}{1.42}
\begin{tabular}{lcccccc}
\toprule
 & \multicolumn{3}{c}{Per-patch accuracy} & \multicolumn{3}{c}{Hard-cluster accuracy} \\
\cmidrule(lr){2-4}\cmidrule(lr){5-7}
\textbf{Model} & RGB & All 12 & Average & RGB & All 12 & Average \\
\midrule
Linear (image stats) & 0.327 & 0.642 & 0.485 & 0.02 & 0.45 & 0.24 \\
k-NN (image stats) & 0.428 & 0.626 & 0.527 & 0.09 & 0.34 & 0.22 \\
ResNet-18 (fine-tuned end-to-end) & 0.712 & 0.822 & 0.767 & 0.34 & 0.72 & 0.53 \\
ResNet-50 (supervised ImageNet) & 0.632 & 0.632 & 0.632 & 0.36 & 0.36 & 0.36 \\
DINOv3 (web) & 0.650 & 0.650 & 0.650 & 0.36 & 0.36 & 0.36 \\
ResNet-50 SSL4EO MoCo (RGB ckpt) & 0.652 & 0.652 & 0.652 & 0.26 & 0.26 & 0.26 \\
DINOv3 & 0.735 & 0.735 & 0.735 & 0.53 & 0.53 & 0.53 \\
DOFA-Base & 0.698 & 0.767 & 0.732 & 0.42 & 0.59 & 0.51 \\
DOFA-Large & 0.723 & 0.780 & 0.752 & 0.42 & 0.64 & 0.53 \\
Panopticon ViT-B/14 & 0.727 & 0.805 & 0.766 & 0.51 & 0.70 & 0.60 \\
TerraMind-L & 0.674 & 0.864 & 0.769 & 0.43 & 0.72 & 0.58 \\
OlmoEarth v1.3-Base & 0.678 & \textbf{0.867} & 0.773 & 0.43 & \textbf{0.79} & 0.61 \\
\textbf{EO-DINO (ours)} & \textbf{0.754} & 0.823 & \textbf{0.788} & \textbf{0.64} & 0.70 & \textbf{0.67} \\
\bottomrule
\end{tabular}
\end{minipage}\hfill
\begin{minipage}[t]{0.315\textwidth}\vspace{0pt}\centering
\includegraphics[width=\linewidth,height=0.40\textheight,keepaspectratio]{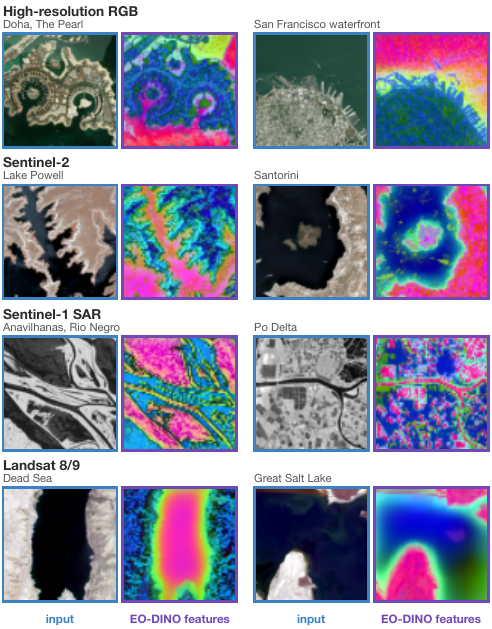}
\captionof{figure}{\textbf{Dense features across sensors.} Each pair shows the observation and the first three PCA components of its frozen EO-DINO features (64$\times$64 grid, 1024$\times$1024 crop), fitted per image. High-resolution imagery: Esri World Imagery~\cite{esriWorldImagery}.}
\label{fig:9}
\end{minipage}
\end{figure*}

\subsection{Spectral reliance on Similar-but-Different}\label{sec:5.3}

Similar-but-Different \cite{ref24} tests spectral discrimination on 30,927 Sentinel-2 L2A patches from ten WorldCover classes. Different-class patches have similar RGB mean and texture but differ in near-infrared response. Its 53 held-out clusters of 2--4 patches count as correct only when every member is classified correctly. Following \cite{ref24}, we fit L-BFGS logistic regression \cite{ref25} on frozen RGB-adapter and 12-band MSI-adapter embeddings; baseline results, including ResNets \cite{ref26}, are taken from \cite{ref24}.

EO-DINO leads in RGB-only and average performance (\cref{tab:6}). With all 12 bands, it trails OlmoEarth and TerraMind-L but outperforms DOFA-Large and Panopticon per patch. Its RGB-to-all-band gain supports the MSI adapter\textquotesingle s use of non-visible spectral information rather than RGB appearance alone.

\subsection{Qualitative dense features}\label{sec:5.4}
\Cref{fig:9} visualizes frozen final-layer patch tokens for each sensor route (see also \cref{fig:2}). A \(1024\times1024\) crop yields a \(64\times64\) grid of 1024-dimensional descriptors; SAR inputs use Sentinel-1 RTC VV/VH in dB without mean/std \mbox{normalization}. Per-image PCA maps the first three components to RGB without labels or task-specific optimization. Scene structure is retained, with local detail varying by scene and sensor.

\subsection{Ablations}\label{sec:5.5}

\textbf{Joint training with a dedicated RGB adapter.} We compare MSI-only optical routing with joint RGB + MSI routing. In the MSI-only configuration, multispectral and high-resolution RGB imagery both use the wavelength-conditioned adapter. We introduce a dedicated RGB adapter and continue pretraining, retaining the data, shared-encoder architecture, objectives, and optimizer settings. Multispectral inputs continue to use the MSI adapter. Both configurations are evaluated through the MSI route under \cref{sec:5.1}. \Cref{tab:8} shows gains of 1.95 mIoU on NeonTree and 2.33 on NZ Cattle. Further ablations are in Appendix A.

\par\addvspace{6pt}
\noindent\begin{minipage}{\columnwidth}
\captionsetup{hypcap=false}
\centering
\captionof{table}{\textbf{Dedicated RGB adapter.} MSI-route segmentation mIoU (\%) for MSI-only and joint RGB + MSI optical training.}
\label{tab:8}
\fittable{\begin{tabular}{lccc}
\toprule
\textbf{Dataset} & \textbf{MSI only} & \textbf{RGB + MSI} & \textbf{Gain} \\
\midrule
NeonTree & 61.10 & 63.05 & +1.95 \\
NZ Cattle & 81.20 & 83.53 & +2.33 \\
\bottomrule
\end{tabular}}
\end{minipage}\par\addvspace{8pt}

\textbf{SIGReg versus KoLeo.} DINOv3 \cite{ref10} spreads class-token embeddings within each batch with KoLeo regularization \cite{ref58}. EO-DINO instead uses SIGReg \cite{ref5}, which matches the embedding distribution to an isotropic Gaussian along random one-dimensional projections. We compare two recipes: the KoLeo recipe uses KoLeo with weight 0.1, and the SIGReg recipe disables KoLeo and applies SIGReg with weight 0.03. Both are evaluated through the RGB adapter, as these datasets are RGB-only. SIGReg improves all three tasks (+2.53, +2.43, and +1.57 mIoU), by 2.17 mIoU on average (\cref{tab:9}).

\begin{table}[t]
\centering
\caption{\textbf{SIGReg versus KoLeo.} RGB-adapter mIoU (\%).}
\label{tab:9}
\fittable{\begin{tabular}{lccc}
\toprule
\textbf{Dataset} & \textbf{KoLeo} & \textbf{SIGReg} & \textbf{Gain} \\
\midrule
NeonTree & 62.12 & 64.65 & +2.53 \\
NZ Cattle & 82.20 & 84.63 & +2.43 \\
PV4GER & 94.53 & 96.10 & +1.57 \\
\textbf{Average} & \textbf{79.62} & \textbf{81.79} & \textbf{+2.17} \\
\bottomrule
\end{tabular}}
\end{table}

\section{Conclusion}\label{sec:7}

Earth observation spans sensors with different channels and measurement physics, which has tied self-supervised models to particular sensors, fixed band layouts, or paired multimodal data. EO-DINO shows that these restrictions are not necessary. By confining sensor-specific processing to lightweight input adapters, one shared encoder learns from high-resolution RGB, multispectral, and SAR imagery through self-distillation, without labels or paired acquisitions.

The resulting frozen encoder transfers to classification, segmentation, and change detection with the best average rank among the evaluated models, localizes objects from a few examples without training, and uses spectral information beyond the visible bands. A single self-supervised encoder can therefore serve as a common representation across Earth observation sensors. Future work will extend it to sensors unseen during pretraining.

\clearpage
\setlength{\textfloatsep}{10pt plus 2pt minus 2pt}
\setlength{\dbltextfloatsep}{10pt plus 2pt minus 2pt}
\twocolumn[{\centering
  \phantomsection\pdfbookmark[0]{Supplementary Material}{supplement}
  {\LARGE\bfseries Supplementary Material\par}\vspace{12pt}
}]
\appendix
\raggedbottom
\section{Ablations}\label{sec:A}

\subsection{Aligning EO-DINO with text}\label{sec:A.1}

We align EO-DINO\textquotesingle s patch features with a text embedding space for zero-shot classification by training a lightweight head on top of the frozen EO-DINO backbone. The head is trained with EO-DINO\textquotesingle s existing self-supervised objective (\cref{sec:3.6}) and an additional CLIP-style \cite{ref52} InfoNCE contrastive loss \cite{ref57} between image and text embeddings. No localization labels or bounding boxes are used to train the head. \Cref{tab:A1} reports the results.

We evaluate whether text alignment also improves the few-shot prototype-matching performance of \cref{sec:5.2}. The evaluation uses the same dataset, 10\%-instance prototypes, and tiling, scores each class by the best IoU over a cosine-similarity threshold sweep rather than by AP, and replaces only the raw EO-DINO patch tokens with the head\textquotesingle s output patch tokens. We evaluate a head checkpoint taken after its training had stabilized.

\par\smallskip\noindent\begin{minipage}{\linewidth}
\centering
\captionof{table}{\textbf{Few-shot IoU, raw EO-DINO patch tokens vs. the same backbone with the auxiliary head.} Values are best-threshold IoU (\%) with the NWPU VHR-10 prototypes and tiling of \cref{tab:4} in \cref{sec:5.2}.}
\label{tab:A1}
\fittable{\begin{tabular}{lccc}
\toprule
\textbf{Class} & \textbf{Raw EO-DINO} & \textbf{EO-DINO + auxiliary head} & \textbf{Gain} \\
\midrule
Tennis court & 38.0 & \textbf{73.2} & +35.2 \\
Ground track field & 29.7 & \textbf{58.8} & +29.1 \\
Storage tank & 38.6 & \textbf{67.1} & +28.5 \\
Basketball court & 30.8 & \textbf{56.7} & +25.9 \\
Baseball diamond & 41.5 & \textbf{60.6} & +19.1 \\
Vehicle & 18.3 & \textbf{37.4} & +19.1 \\
Harbor & 44.6 & \textbf{61.8} & +17.2 \\
Bridge & 20.1 & \textbf{35.1} & +15.0 \\
Airplane & 30.9 & \textbf{36.8} & +6.0 \\
Ship & 42.0 & \textbf{45.1} & +3.1 \\
\textbf{Mean (10 classes)} & \textbf{33.4} & \textbf{53.3} & \textbf{+19.8} \\
\bottomrule
\end{tabular}}
\end{minipage}\par\smallskip

All ten classes improve. Gains appear both on classes the raw backbone handled well (harbor, baseball diamond) and on weak ones (vehicle, bridge), and are largest on compact, regularly shaped classes (tennis court, ground track field, storage tank, basketball court). The smallest gains are on airplane and ship; ship was already the raw backbone\textquotesingle s second-best class (42.0 IoU). This suggests that the head improves feature separation generally rather than for one object type.

The baseline is the final released EO-DINO checkpoint, and the auxiliary head is trained on top of the frozen backbone. Two limitations remain. First, there is no control head trained with the same self-supervised objective but without the text loss, and the head changes the output dimensionality, so the contribution of text alignment are not be separated from that of an additional trained head of different capacity. Second, the remote sensing image-text training corpora have substantial vocabulary overlap with NWPU VHR-10\textquotesingle s object categories, including courts, fields, tanks, and vehicles; part of the gain may therefore reflect semantic overlap rather than broader feature transfer. These results support the effectiveness of the text-aligned features on this benchmark, but do not isolate a causal effect of text alignment or establish gains across dense prediction tasks.

\subsection{Band and adapter-routing ablation}\label{sec:A.2}

Unlike A.1, this ablation keeps the checkpoint fixed and varies only what is fed into the frozen backbone and through which adapter. No retraining or architecture change is involved. We evaluate on m-EuroSAT (GEO-Bench), extracting the frozen class token and fitting a linear probe (SGD, momentum 0.9, cosine LR schedule, 2400 iterations), with every configuration resized to \(224\times224\). We compare the native RGB bands (B4/B3/B2) with a SWIR and red-edge combination (RedEdge1 at 705nm, SWIR1 at 1610nm, SWIR2 at 2190nm), each routed through both the RGB adapter and the wavelength-conditioned MSI adapter, with routing to the MSI adapter forced explicitly for the inputs it would not normally receive.

\par\smallskip\noindent\begin{minipage}{\linewidth}
\centering
\captionof{table}{\textbf{m-EuroSAT linear-probe accuracy under band and adapter-routing ablation.}}
\label{tab:A3}
\fittable{\begin{tabular}{lcc}
\toprule
\textbf{Input bands} & \textbf{Adapter} & \textbf{Accuracy (\%)} \\
\midrule
RGB & RGB adapter & \textbf{97.00} \\
RGB & MSI adapter (forced) & 96.40 \\
SWIR1 + SWIR2 + RedEdge1 & RGB adapter (forced) & 87.80 \\
SWIR1 + SWIR2 + RedEdge1 & MSI adapter & \textbf{91.00} \\
\bottomrule
\end{tabular}}
\end{minipage}\par\smallskip

With RGB inputs, the RGB adapter scores 97.00\% and the forced MSI route scores 96.40\% (\cref{tab:A3}). With the same three SWIR and red-edge bands, the wavelength-conditioned MSI adapter scores 91.00\%, compared with 87.80\% for the RGB adapter. The linear probe is refit for each row; the backbone remains frozen.

\subsection{Cumulative band ablation}\label{sec:A.3}

\begin{figure*}[tbp]
\centering
\begin{minipage}[t]{0.52\textwidth}\centering\vspace{0pt}
\includegraphics[width=\linewidth]{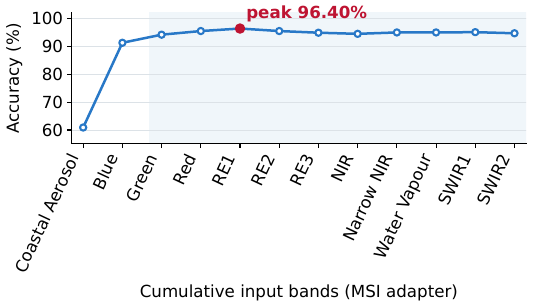}
\captionof{figure}{\textbf{Cumulative band ablation on m-EuroSAT (MSI adapter).} X-axis: the band added at each cumulative step, in native Sentinel-2 order. Y-axis: linear-probe accuracy on the frozen class token. Accuracy rises sharply from a single band (60.90\%) through Blue (91.30\%) and Green (94.20\%), peaks at 96.40\% after adding Red Edge 1 (5 bands: Coastal Aerosol, Blue, Green, Red, Red Edge 1), and then oscillates within a 1.0-point range (94.50\%--95.50\%) through all remaining bands up to the full 12-band stack (94.70\%).}
\label{fig:12}
\end{minipage}\hfill
\begin{minipage}[t]{0.46\textwidth}\centering\vspace{0pt}
\captionof{table}{\textbf{m-EuroSAT linear-probe accuracy, cumulative bands through the MSI adapter.}}
\label{tab:A4}
\fittable{\begin{tabular}{lcc}
\toprule
\textbf{\# bands} & \textbf{Bands included} & \textbf{Accuracy (\%)} \\
\midrule
1 & Coastal Aerosol & 60.90 \\
2 & + Blue & 91.30 \\
3 & + Green & 94.20 \\
4 & + Red & 95.50 \\
5 & + Red Edge 1 & \textbf{96.40} \\
6 & + Red Edge 2 & 95.50 \\
7 & + Red Edge 3 & 94.90 \\
8 & + NIR & 94.50 \\
9 & + Narrow NIR / Red Edge 4 & 95.00 \\
10 & + Water Vapour & 95.00 \\
11 & + SWIR1 & 95.10 \\
12 & + SWIR2 (all bands) & 94.70 \\
\bottomrule
\end{tabular}}
\end{minipage}
\end{figure*}

The preceding ablation compares two fixed three-band combinations. On the same checkpoint, we add bands one at a time through the wavelength-conditioned MSI adapter to measure how much each contributes to m-EuroSAT accuracy. We route Sentinel-2\textquotesingle s twelve bands through the MSI adapter cumulatively in native band order (Coastal Aerosol, Blue, Green, Red, Red Edge 1--3, NIR, Narrow NIR / Red Edge 4, Water Vapour, SWIR1, SWIR2), retraining only the linear probe at each step with the backbone otherwise unchanged (\cref{fig:12} and \cref{tab:A4}).

Accuracy rises sharply through the first visible bands and peaks once Red Edge 1 is added (\cref{fig:12} and \cref{tab:A4}); the remaining seven bands, including both SWIR channels, do not improve on that peak in this sweep. These results do not establish that the added bands contain no useful information or that the differences are statistically significant. This is specific to m-EuroSAT\textquotesingle s land-cover categories and is not a general claim that later Sentinel-2 bands are uninformative: \Cref{sec:5.3}\textquotesingle s Similar-but-Different results, on a benchmark built so that non-visible bands are necessary, show the opposite pattern.

\subsection{JEPA versus DINO objectives}\label{sec:A.4}

We also trained an EO-JEPA model, which adapts V-JEPA 2.1 \cite{ref4} to EO imagery; we refer readers to that work for the underlying architecture and prediction losses. We use Sentinel-2 and Landsat-8 time series of the same location as temporal inputs, alongside single high-resolution RGB images. Our modifications include smaller spatial masks for fine EO structures and Gram anchoring with auxiliary feature matching to a frozen teacher reference. Unlike this temporal pretraining setup, EO-DINO learns from individual images using the self-distillation recipe described in \cref{sec:3.6}. \Cref{tab:A5} compares the two.

The comparison experiment was conducted on 13 datasets from standard benchmarks (9 tasks from PANGAEA and 4 from GEO-Bench) covering segmentation, single and multi label classification, and change detection. The experiments were run on Nvidia H100 GPU using 10 seeds, and the mean results are reported in \cref{tab:A5}. The detailed experimental setup is described in \cref{sec:C}. 

\par\smallskip\noindent\begin{minipage}{\linewidth}
\centering
\captionof{table}{\textbf{Performance of EO-JEPA and EO-DINO} Values are in percentages: mIoU for Segmentation and Change Detection tasks , top-1 accuracy for classification task, and micro mAP for multi-label classification task. EO-JEPA values are from our separately trained EO-JEPA model; EO-DINO values use the RGB route reported in \cref{sec:5}
The models were evaluated on GEO-Bench using their respective setups; this comparison is descriptive because training recipes, architectures and temporal aspects differ.}
\label{tab:A5}
\fittable{\begin{tabular}{lccc}
\toprule
\textbf{Dataset} & \textbf{Task} & \textbf{EO-JEPA} & \textbf{EO-DINO} \\
\midrule
AI4SmallFarms & Segmentation & 25.84 & \textbf{26.77} \\
CropTypeMapping & Segmentation & \textbf{38.14} & 34.09 \\
DynamicEarthNet & Segmentation & 34.74 & \textbf{42.68} \\
FiveBillionPixels & Segmentation & 65.13 & \textbf{69.50} \\
HLS Burn Scars & Segmentation & 80.68 & \textbf{86.81} \\
MADOS & Segmentation & 52.47 & \textbf{63.17} \\
PASTIS & Segmentation & 21.07 & \textbf{28.84} \\
Sen1Floods11 & Segmentation & 84.81 & \textbf{88.75} \\
NeonTree & Segmentation & 60.10 & \textbf{64.65} \\
Chesapeake & Segmentation & 73.40 & \textbf{76.44} \\
EuroSAT & Classification & \textbf{97.10} & 97.00 \\
BigEarthNet & Multi-label classification & \textbf{73.20} & 72.95 \\
SpaceNet & Change Detection & 54.62 & \textbf{62.37} \\
\bottomrule
\end{tabular}}
\end{minipage}\par\smallskip

The JEPA-based recipe generally trailed the DINO-based recipe on fine-grained segmentation and change detection tasks, although on the AI4SmallFarms dataset, EO-DINO’s mean performance was within one standard deviation of EO-JEPA’s mean. The two model variants were found to be close on EuroSAT and BigEarthNet classification (\cref{tab:A5}) as well. 
\unskip{}
This pattern motivates our use of DINO-style self-distillation for fine-grained spatial representations,
\unskip{}
while not isolating the training objective as the sole cause of the segmentation differences.

\FloatBarrier
\section{Model details}\label{sec:B}

\FloatBarrier
\noindent\begin{minipage}{\linewidth}

\Cref{tab:A2} lists the backbone specification.

\centering
\captionof{table}{\textbf{Backbone specification.}}
\label{tab:A2}
\fittable{\begin{tabular}{lc}
\toprule
\textbf{Component} & \textbf{Specification} \\
\midrule
Shared encoder & ViT-L/16 \\
Transformer blocks & 24 \\
Embedding dimension & 1024 \\
Attention heads & 16 \\
Attention head dimension & 64 \\
MLP hidden dimension & 4096 \\
Positional encoding & Axial RoPE \\
Class tokens & 1 \\
Mask tokens & 1 \\
LayerScale initialization & \(10^{-5}\) \\
Dense feature blocks & 4, 11, 17, 23 \\
Patch output dimension & 1024 \\
Concatenated dense dimension & 4096 \\
Total parameters & 317M \\
\bottomrule
\end{tabular}}

\end{minipage}\par

\section{Dataset and metric details}\label{sec:C}

\begin{figure}[htb]
\centering
\includegraphics[width=\linewidth]{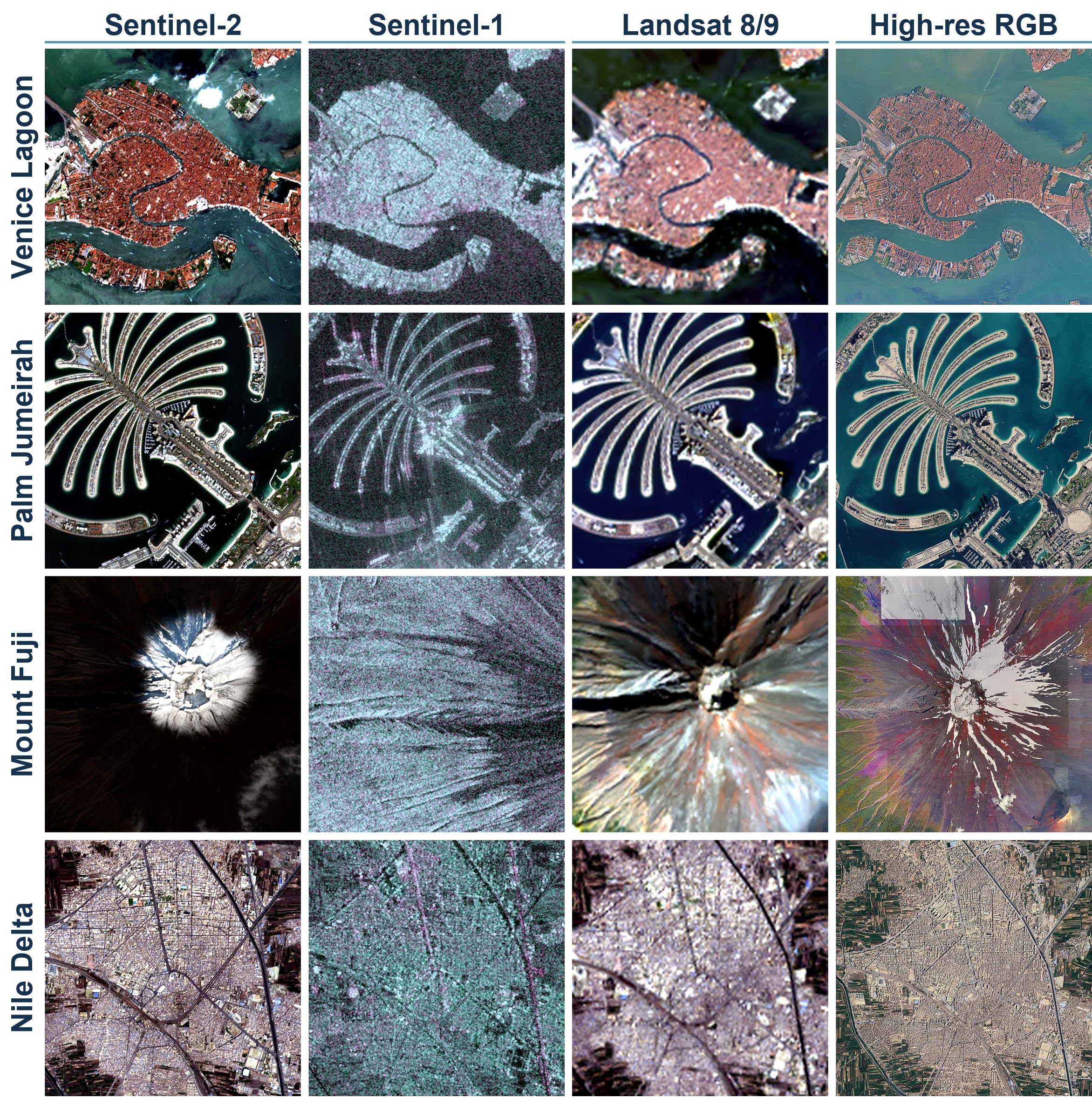}
\caption{\textbf{Multi-sensor observations from the data engine.} Rows are locations; columns are Sentinel-2, Sentinel-1, Landsat, and high-resolution RGB, routed through the MSI, SAR, MSI, and RGB adapters, respectively.}
\label{fig:8}
\end{figure}

The first twelve tasks in \cref{tab:2} are from GEO-Bench \cite{ref8}, and the remaining six are from PANGAEA \cite{ref85}. PV4GER (C) and (S) denote classification and segmentation; SA Crop denotes South Africa Crop Type. \Cref{fig:8} shows the four sensor inputs. The list below gives the evaluation metric for each task.

\begin{itemize}
\tightlist
\item
  \textbf{BigEarthNet:} multilabel classification; micro mAP.
\item
  \textbf{Brick Kiln:} classification; top-1 accuracy.
\item
  \textbf{EuroSAT:} land-use/land-cover classification; top-1 accuracy.
\item
  \textbf{ForestNet:} driver-of-deforestation classification; top-1 accuracy.
\item
  \textbf{PV4GER classification:} photovoltaic classification; top-1 accuracy.
\item
  \textbf{So2Sat:} local climate-zone classification using optical and SAR features; top-1 accuracy.
\item
  \textbf{NeonTree:} tree-crown segmentation; macro mIoU.
\item
  \textbf{New Zealand Cattle:} cattle segmentation; macro mIoU.
\item
  \textbf{Cashew:} plantation segmentation; macro mIoU.
\item
  \textbf{South Africa Crop Type:} crop-type segmentation; macro mIoU.
\item
  \textbf{Chesapeake:} land-cover segmentation; macro mIoU.
\item
  \textbf{PV4GER segmentation:} photovoltaic segmentation; macro mIoU.
\item
  \textbf{HLS Burn Scars:} burn-scar segmentation from six-band Harmonized Landsat-Sentinel imagery; macro mIoU.
\item
  \textbf{Sen1Floods11:} flood segmentation using Sentinel-2 optical and Sentinel-1 VV/VH imagery; macro mIoU.
\item
  \textbf{MADOS:} marine debris and oil-spill segmentation from eleven Sentinel-2 bands; macro mIoU.
\item
  \textbf{CropTypeMapping:} four-class crop mapping in South Sudan (sorghum, maize, rice, and groundnut), using six-frame Sentinel-2 and Sentinel-1 sequences; macro mIoU. This is distinct from GEO-Bench\textquotesingle s South Africa Crop Type dataset.
\item
  \textbf{DynamicEarthNet:} land-cover segmentation from six-frame, four-band PlanetScope sequences; macro mIoU.
\item
  \textbf{SpaceNet7:} building change detection from two RGB PlanetScope dates; mean IoU over the change and no-change classes.
\end{itemize}

\textbf{Evaluation protocols.} GEO-Bench classification uses frozen global image features and a linear probe trained for 2,400 SGD iterations with momentum 0.9, zero weight decay, batch size 32, and a cosine schedule. Feature pooling and input size follow each model\textquotesingle s configuration. The learning rate is selected on validation from an eleven-point grid spanning 10\textsuperscript{-5} to 1; the selected probe is evaluated on the test split. Each reported value averages test results from ten seeds (1--10), with the learning rate and checkpoint selected on validation in each run.

\begin{table*}[!b]
\noindent\begin{minipage}{\linewidth}
\centering
\captionsetup{hypcap=false}
\captionof{table}{\textbf{GEO-Bench classification over multiple runs (\%).} Mean $\pm$ sample standard deviation of top-1 accuracy (micro mAP for BigEarthNet) across random seeds. Default follows \cref{tab:2}; RGB and MSI use optical inputs only. SAR denotes optical--SAR fusion on So2Sat and is not applicable elsewhere. The highest mean in each column is in bold and the second highest is underlined.}
\label{tab:A8}
\small
\begin{tabular*}{\linewidth}{@{\extracolsep{\fill}}lcccccc@{}}
\toprule
\textbf{Model} & \textbf{BigEarthNet} & \textbf{Brick Kiln} & \textbf{EuroSAT} & \textbf{ForestNet} & \textbf{PV4GER (C)} & \textbf{So2Sat} \\
\midrule
TerraMind-L & 69.46 $\pm$ 0.04 & 95.70 $\pm$ 0.23 & \underline{95.50} $\pm$ 0.23 & \underline{54.70} $\pm$ 0.34 & 95.50 $\pm$ 0.15 & 56.70 $\pm$ 0.74 \\
DINOv3 & 72.67 $\pm$ 0.07 & \textbf{97.00} $\pm$ 0.23 & 95.10 $\pm$ 0.31 & 53.50 $\pm$ 1.21 & \underline{96.20} $\pm$ 0.17 & 58.00 $\pm$ 1.03 \\
OlmoEarth v1.3 & 72.84 $\pm$ 0.03 & 95.80 $\pm$ 0.16 & 94.70 $\pm$ 0.34 & 50.10 $\pm$ 0.56 & 94.80 $\pm$ 0.24 & \textbf{62.00} $\pm$ 1.07 \\
DOFA & 54.77 $\pm$ 0.04 & 96.30 $\pm$ 0.19 & 87.10 $\pm$ 0.29 & 51.30 $\pm$ 0.93 & \textbf{96.50} $\pm$ 0.46 & 56.70 $\pm$ 0.53 \\
Prithvi EO 2.0 & 52.31 $\pm$ 0.09 & 88.90 $\pm$ 0.49 & 86.40 $\pm$ 0.15 & 49.50 $\pm$ 1.77 & 95.10 $\pm$ 0.33 & 47.10 $\pm$ 0.79 \\
RAMEN-B & 47.80 $\pm$ 0.02 & 92.50 $\pm$ 0.18 & 89.80 $\pm$ 0.40 & 45.20 $\pm$ 0.51 & 93.60 $\pm$ 0.38 & 44.40 $\pm$ 0.34 \\
\midrule[0.25pt]
EO-DINO (default) & \textbf{73.81} $\pm$ 0.06 & \underline{96.90} $\pm$ 0.07 & 94.70 $\pm$ 0.28 & 52.60 $\pm$ 0.54 & 95.00 $\pm$ 0.28 & \underline{59.00} $\pm$ 0.55 \\
\midrule[0.5pt]
EO-DINO (RGB) & \underline{72.95} $\pm$ 0.04 & 96.70 $\pm$ 0.33 & \textbf{97.00} $\pm$ 0.21 & \textbf{56.40} $\pm$ 0.58 & 95.00 $\pm$ 0.28 & 56.92 $\pm$ 1.24 \\
EO-DINO (MSI) & \textbf{73.81} $\pm$ 0.06 & \underline{96.90} $\pm$ 0.07 & 94.70 $\pm$ 0.28 & 52.60 $\pm$ 0.54 & 96.00 $\pm$ 0.19 & 56.20 $\pm$ 0.90 \\
EO-DINO (MSI+SAR) & -- & -- & -- & -- & -- & \underline{59.00} $\pm$ 0.55 \\

\bottomrule
\end{tabular*}
\end{minipage}
\end{table*}

GEO-Bench segmentation uses a DPT decoder on four intermediate feature levels (blocks 4, 11, 17, and 23 for EO-DINO). The decoder is trained for 40,000 AdamW iterations with batch size 8, weight decay 10\textsuperscript{-3}, a 1,500-iteration warmup, and a cosine schedule. Training uses random resizing, 512$\times$512 crops, and horizontal flips; inference uses 512$\times$512 sliding windows with stride 341. Learning rates are selected from \{3$\times$10\textsuperscript{-5}, 10\textsuperscript{-4}, 3$\times$10\textsuperscript{-4}, 10\textsuperscript{-3}\}. The reported segmentation scores are the best validation mIoU from this sweep.

PANGAEA uses UPerNet decoders with 512 channels, trained for 80 epochs with batch size 8 in full precision. Each reported value averages test results from ten seeds (42, 44, 48, 56, 72, 104, 168, 296, 552, and 1064), with the checkpoint selected on validation in each run. CropTypeMapping and DynamicEarthNet encode six frames independently and apply L-TAE at each feature level before decoding. SpaceNet7 concatenates features from two dates in a Siamese UPerNet decoder; evaluation uses the first and middle usable dates. SpaceNet7 uses Dice loss; the other tasks use cross-entropy. CropTypeMapping uses whole-image inference, and the other tasks use sliding-window inference.

\textbf{Sensor inputs and fusion.} The default adapter follows \cref{eq:1}: SAR for \(\lambda_1=-1\), RGB for three-channel RGB inputs, and MSI otherwise. For paired optical and SAR inputs, we concatenate class tokens on So2Sat and patch features at each decoder level on Sen1Floods11 and CropTypeMapping.

\textbf{Model configurations.} The Prithvi EO 2.0 row uses the 600M model on GEO-Bench and PANGAEA. On the PANGAEA fusion tasks, DOFA stacks the available optical and SAR bands, TerraMind averages its Sentinel-2 and Sentinel-1 feature outputs, and OlmoEarth uses both modalities. RAMEN uses the available bands at its model-specific spatial resolutions. Prithvi receives its six optical bands, and DINOv3 receives RGB. Dataset-specific preprocessing and input resolutions follow the corresponding model configurations.

\section{Empirical distribution of downstream scores over independent runs}\label{sec:D}

Frozen-encoder evaluation involves several sources of randomness that are independent of the encoder itself: the initialization of the linear probe or decoder, the order in which training samples are drawn, and the random data augmentation applied during training. To characterize how much the downstream scores depend on these factors, we repeat every evaluation with multiple random seeds while keeping the frozen encoder, the data splits, the input preprocessing, and hyperparameter search settings fixed. Each run is executed on Nvidia H200 GPU and follows the experimental setup in Appendix \cref{sec:C}. Classification and PANGAEA report test scores after validation-based model selection; GEO-Bench segmentation reports validation mIoU.

\begin{figure*}[p]
\noindent\begin{minipage}{\linewidth}
\centering
\captionsetup{hypcap=false}
\newlength{\runpanelwidth}
\setlength{\runpanelwidth}{0.325\linewidth}
\includegraphics[width=\runpanelwidth]{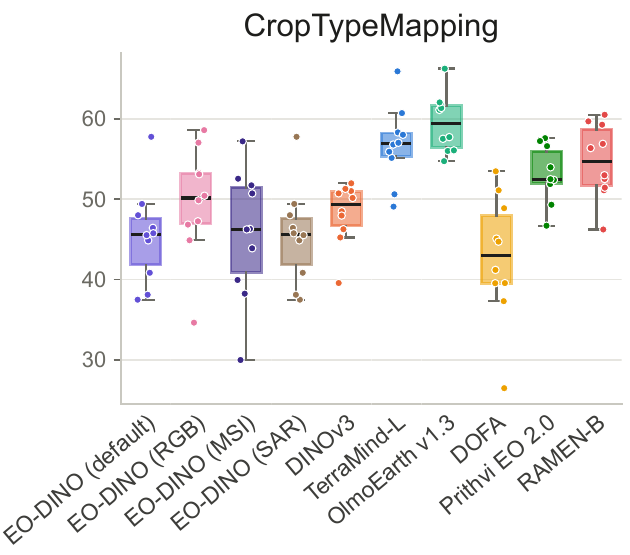}\hfill
\includegraphics[width=\runpanelwidth]{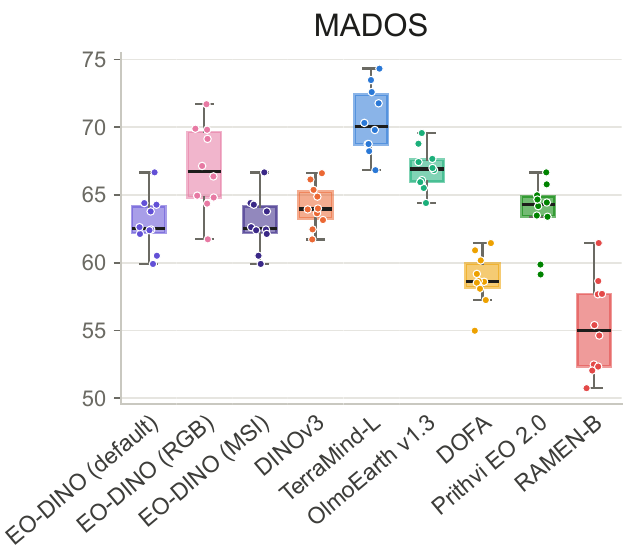}\hfill
\includegraphics[width=\runpanelwidth]{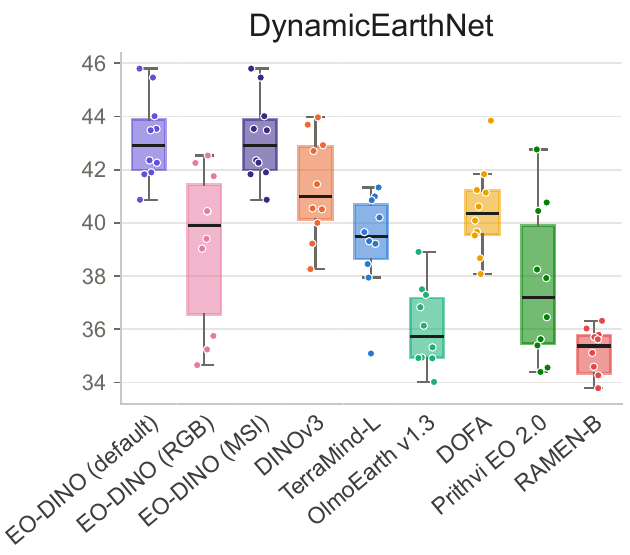}\\[4pt]
\includegraphics[width=\runpanelwidth]{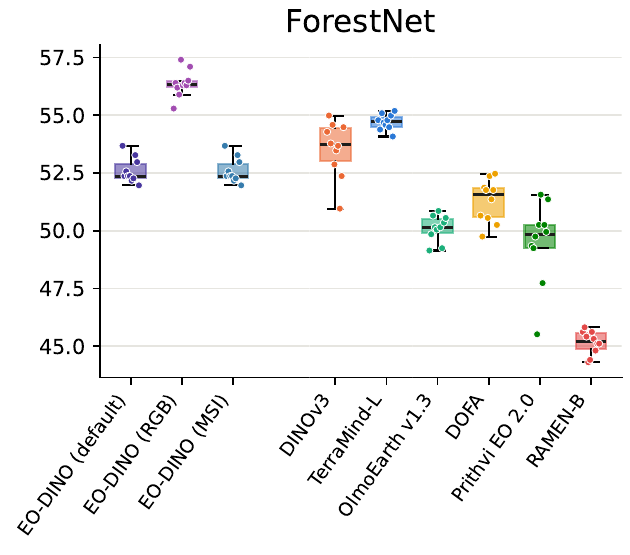}\hfill
\includegraphics[width=\runpanelwidth]{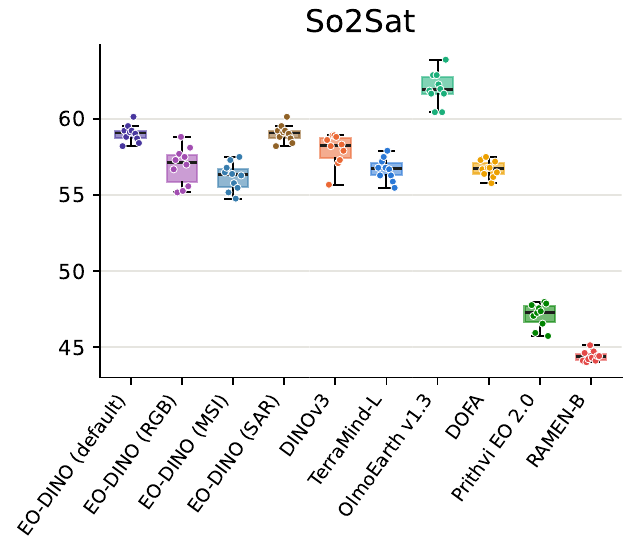}\hfill
\includegraphics[width=\runpanelwidth]{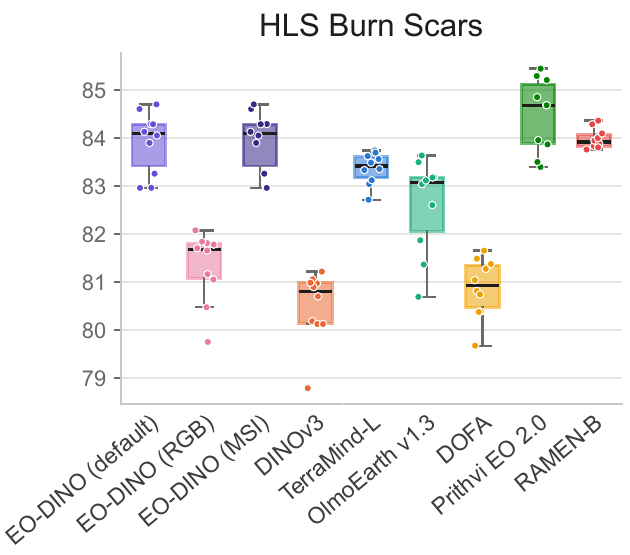}\\[4pt]
\includegraphics[width=\runpanelwidth]{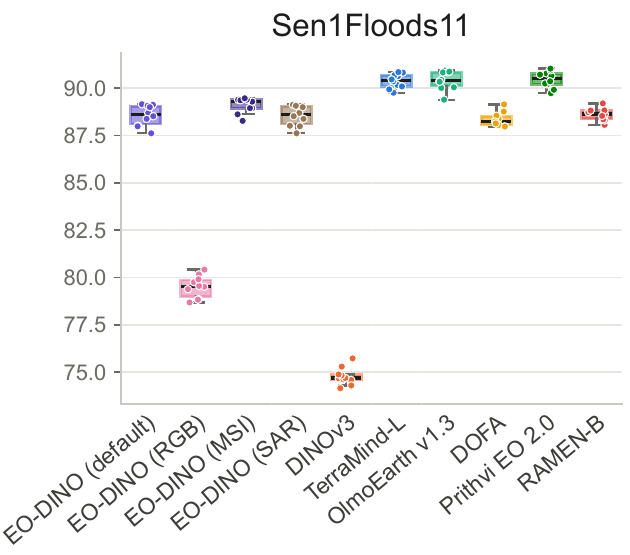}\hfill
\includegraphics[width=\runpanelwidth]{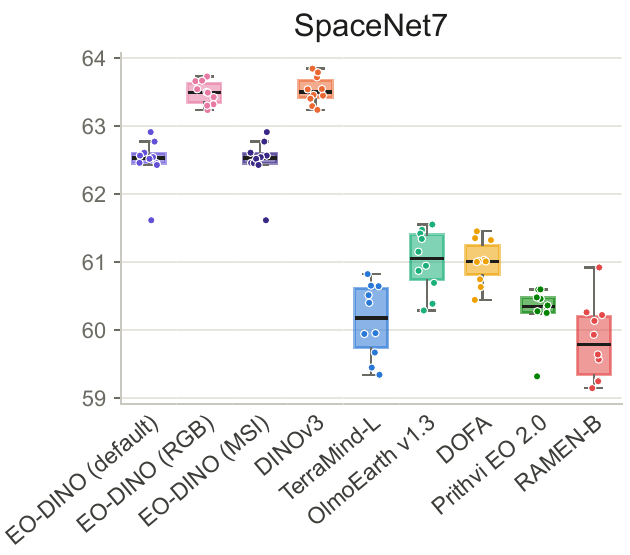}\hfill
\includegraphics[width=\runpanelwidth]{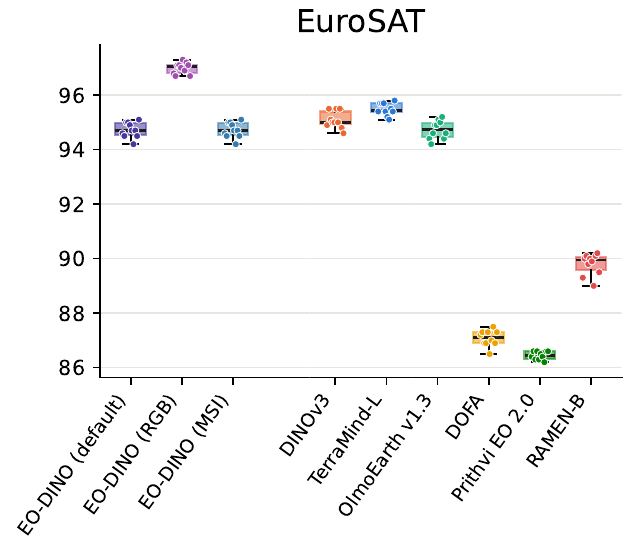}\\[4pt]
\includegraphics[width=\runpanelwidth]{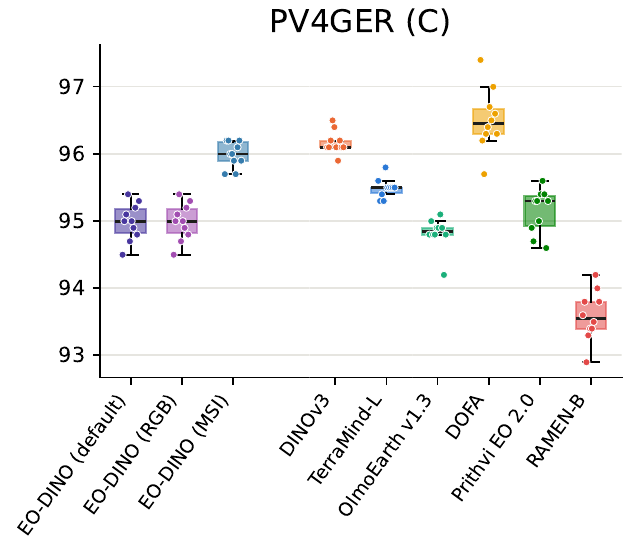}\hfill
\includegraphics[width=\runpanelwidth]{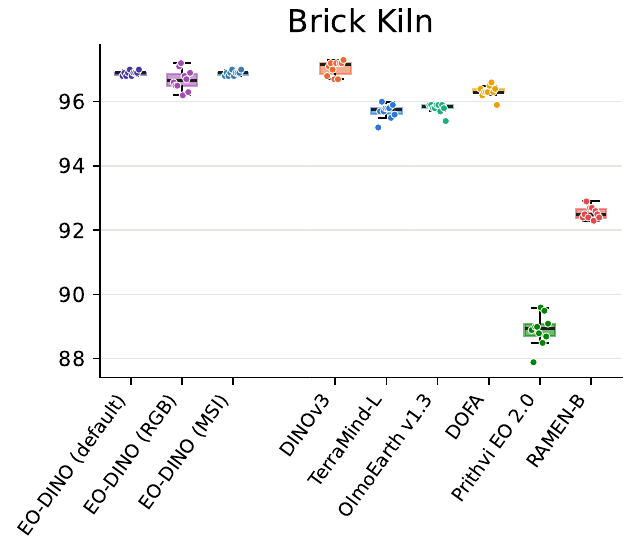}\hfill
\includegraphics[width=\runpanelwidth]{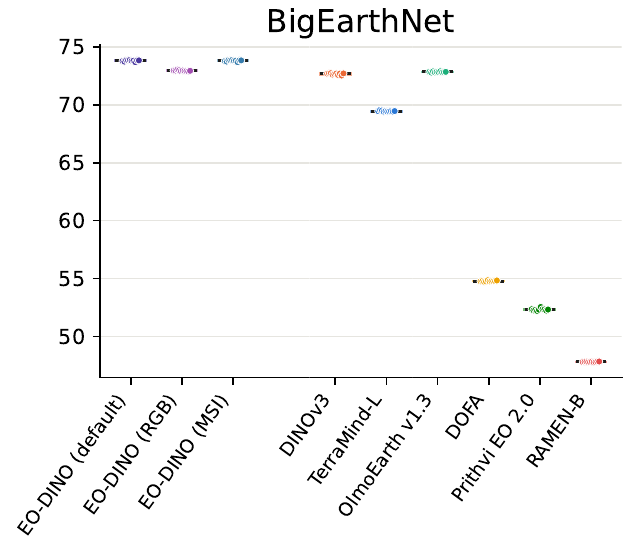}
\captionof{figure}{\textbf{Per-run downstream scores.} Each panel shows one task; each box summarizes one model or adapter configuration (median line, interquartile box, whiskers at 1.5$\times$ the interquartile range), and dots are individual runs. Tasks are ordered by the spread across runs, and each panel has its own vertical scale.}
\label{fig:13}
\end{minipage}
\end{figure*}

\Cref{tab:A8}, \cref{tab:A9}, and \cref{tab:A10} summarize GEO-Bench classification, GEO-Bench segmentation, and PANGAEA, respectively. For both GEO-Bench tables, the EO-DINO default row matches \cref{tab:2}; a default that uses the same adapter is not an independent experiment. \Cref{fig:13} shows individual scores for the twelve displayed classification and PANGAEA tasks: each box spans the interquartile range, the horizontal line marks the median, the whiskers extend to 1.5 times the interquartile range, and the dots are individual runs.

On most tasks, the variation between runs is small relative to the differences between models. Standard deviations remain below one point for every model on BigEarthNet and on all GEO-Bench segmentation tasks. The largest spread occurs on CropTypeMapping and MADOS, which have comparatively few training samples and strongly imbalanced classes, and where all models are more sensitive to the random seed. On BigEarthNet, the default MSI route has the highest mean; on EuroSAT and ForestNet, the RGB ablation has the highest mean.

\twocolumn[{
\noindent\begin{minipage}{\linewidth}
\centering
\captionsetup{hypcap=false}
\captionof{table}{\textbf{GEO-Bench segmentation (validation mIoU \%).} Mean $\pm$ sample standard deviation across runs. Dashes indicate no SAR input. The highest displayed score in each column is bold and the second highest is underlined.}
\label{tab:A9}
\small\renewcommand{\arraystretch}{0.94}
\begin{tabular*}{\linewidth}{@{\extracolsep{\fill}}lcccccc@{}}
\toprule
\textbf{Model} & \textbf{NeonTree} & \textbf{NZ Cattle} & \textbf{Cashew} & \textbf{SA Crop} & \textbf{Chesapeake} & \textbf{PV4GER (S)} \\
\midrule
TerraMind-L & 60.39 $\pm$ 0.50 & 83.70 $\pm$ 0.22 & 92.00 $\pm$ 0.15 & \underline{40.39} $\pm$ 0.19 & 75.80 $\pm$ 0.55 & 95.14 $\pm$ 0.22 \\
DINOv3 & \underline{64.40} $\pm$ 0.27 & \underline{84.55} $\pm$ 0.24 & \textbf{94.30} $\pm$ 0.10 & 38.43 $\pm$ 0.38 & \textbf{76.66} $\pm$ 0.06 & \underline{96.00} $\pm$ 0.08 \\
OlmoEarth v1.3 & 56.77 $\pm$ 0.20 & 79.29 $\pm$ 0.32 & 83.49 $\pm$ 0.21 & 36.81 $\pm$ 0.04 & 63.68 $\pm$ 0.46 & 92.73 $\pm$ 0.10 \\
DOFA & 60.65 $\pm$ 0.24 & 83.22 $\pm$ 0.09 & 81.20 $\pm$ 0.35 & 36.70 $\pm$ 0.17 & 73.90 $\pm$ 0.13 & 94.98 $\pm$ 0.10 \\
Prithvi EO 2.0 & 56.30 $\pm$ 0.73 & 79.04 $\pm$ 0.18 & 90.20 $\pm$ 0.33 & 35.17 $\pm$ 0.36 & 73.60 $\pm$ 0.34 & 94.80 $\pm$ 0.12 \\
RAMEN-B & 53.51 $\pm$ 0.19 & 58.94 $\pm$ 0.08 & 49.41 $\pm$ 0.52 & 33.76 $\pm$ 0.04 & 60.84 $\pm$ 0.35 & 88.57 $\pm$ 0.17 \\
\midrule[0.25pt]
EO-DINO (default) & \textbf{64.65} $\pm$ 0.17 & \textbf{84.63} $\pm$ 0.12 & \underline{94.10} $\pm$ 0.26 & \textbf{40.51} $\pm$ 0.23 & 75.10 $\pm$ 0.63 & \textbf{96.10} $\pm$ 0.09 \\
\midrule[0.5pt]
EO-DINO (RGB) & \textbf{64.65} $\pm$ 0.17 & \textbf{84.63} $\pm$ 0.12 & \underline{94.10} $\pm$ 0.19 & 38.40 $\pm$ 0.21 & \underline{76.44} $\pm$ 0.54 & \textbf{96.10} $\pm$ 0.09 \\
EO-DINO (MSI) & 63.05 $\pm$ 0.24 & 83.53 $\pm$ 0.37 & \underline{94.10} $\pm$ 0.26 & \textbf{40.51} $\pm$ 0.23 & 75.10 $\pm$ 0.63 & 95.41 $\pm$ 0.12 \\
EO-DINO (MSI+SAR) & -- & -- & -- & -- & -- & -- \\
\bottomrule
\end{tabular*}
\end{minipage}
\par\vspace{3pt}
\noindent\begin{minipage}{\linewidth}
\centering
\captionsetup{hypcap=false}
\captionof{table}{\textbf{PANGAEA over multiple runs (mIoU \%).} Mean $\pm$ sample standard deviation across random seeds; SpaceNet7 reports change-detection mIoU. Where EO-DINO's default route is the MSI head, the MSI row repeats it; dashes indicate no SAR input. The highest mean in each column is in bold and the second highest is underlined.}
\label{tab:A10}
\small\renewcommand{\arraystretch}{0.94}
\begin{tabular*}{\linewidth}{@{\extracolsep{\fill}}lcccccc@{}}
\toprule
\textbf{Model} & \textbf{HLS Burn} & \textbf{Sen1Floods11} & \textbf{MADOS} & \shortstack{\textbf{CropType}\\\textbf{Mapping}} & \shortstack{\textbf{Dynamic}\\\textbf{EarthNet}} & \textbf{SpaceNet7 CD} \\
\midrule

TerraMind-L & 83.37 $\pm$ 0.33 & 90.38 $\pm$ 0.38 & \textbf{70.48} $\pm$ 2.46 & \underline{56.76} $\pm$ 4.76 & 39.30 $\pm$ 1.85 & 60.14 $\pm$ 0.54 \\
DINOv3 & 80.51 $\pm$ 0.73 & 74.78 $\pm$ 0.46 & 64.19 $\pm$ 1.57 & 48.28 $\pm$ 3.79 & \underline{41.33} $\pm$ 1.94 & \textbf{63.53} $\pm$ 0.20 \\
OlmoEarth v1.3 & 82.62 $\pm$ 0.98 & \underline{90.41} $\pm$ 0.49 & 66.92 $\pm$ 1.54 & \textbf{59.47} $\pm$ 3.60 & 36.08 $\pm$ 1.52 & 61.01 $\pm$ 0.45 \\
DOFA & 80.89 $\pm$ 0.61 & 88.35 $\pm$ 0.38 & 58.78 $\pm$ 1.86 & 42.74 $\pm$ 7.81 & 40.47 $\pm$ 1.66 & 61.00 $\pm$ 0.32 \\
Prithvi EO 2.0 & \textbf{84.49} $\pm$ 0.75 & \textbf{90.46} $\pm$ 0.44 & 63.66 $\pm$ 2.41 & 53.05 $\pm$ 3.48 & 37.66 $\pm$ 2.88 & 60.29 $\pm$ 0.37 \\
RAMEN-B & \underline{83.99} $\pm$ 0.21 & 88.61 $\pm$ 0.32 & 55.31 $\pm$ 3.48 & 54.71 $\pm$ 4.60 & 35.15 $\pm$ 0.87 & 59.83 $\pm$ 0.56 \\
\midrule[0.25pt]
EO-DINO (default) & 83.92 $\pm$ 0.64 & 88.56 $\pm$ 0.55 & 62.92 $\pm$ 1.97 & 45.43 $\pm$ 5.91 & \textbf{43.15} $\pm$ 1.61 & \underline{63.49} $\pm$ 0.34 \\
\midrule[0.5pt]
EO-DINO (RGB) & 81.34 $\pm$ 0.73 & 79.50 $\pm$ 0.58 & \underline{66.99} $\pm$ 3.11 & 49.60 $\pm$ 6.85 & 39.15 $\pm$ 2.95 & \underline{63.49} $\pm$ 0.17 \\
EO-DINO (MSI) & 83.92 $\pm$ 0.64 & 89.10 $\pm$ 0.39 & 62.92 $\pm$ 1.97 & 45.69 $\pm$ 8.03 & \textbf{43.15} $\pm$ 1.61 & 62.49 $\pm$ 0.34 \\
EO-DINO (MSI+SAR) & -- & 88.56 $\pm$ 0.55 & -- & 45.43 $\pm$ 5.91 & -- & -- \\
\bottomrule
\end{tabular*}
\end{minipage}
\par\medskip
\noindent\begin{minipage}[t]{\columnwidth}
\captionsetup{hypcap=false}
\captionof{table}{\textbf{RGB imagery.}}
\label{tab:adapter-rgb}
\small
\begin{tabular*}{\linewidth}{@{\extracolsep{\fill}}lrr@{}}
\toprule
\textbf{Task} & \textbf{RGB adapter} & \textbf{MSI adapter} \\
\midrule
\multicolumn{3}{@{}l}{\textit{GEO-Bench}} \\
PV4GER (C) & $95.00 \pm 0.28$ & $\mathbf{96.00} \pm 0.19$ \\
NeonTree & $\mathbf{64.65} \pm 0.17$ & $63.05 \pm 0.24$ \\
NZ Cattle & $\mathbf{84.63} \pm 0.12$ & $83.53 \pm 0.37$ \\
PV4GER (S) & $\mathbf{96.10} \pm 0.09$ & $95.41 \pm 0.12$ \\
\midrule
\multicolumn{3}{@{}l}{\textit{PANGAEA}} \\
SpaceNet7 CD & $\mathbf{63.49} \pm 0.17$ & $62.49 \pm 0.34$ \\
\bottomrule
\end{tabular*}
\end{minipage}\hfill
\begin{minipage}[t]{\columnwidth}
\captionsetup{hypcap=false}
\captionof{table}{\textbf{Multispectral imagery.}}
\label{tab:adapter-msi}
\small
\begin{tabular*}{\linewidth}{@{\extracolsep{\fill}}lrr@{}}
\toprule
\textbf{Task} & \textbf{RGB adapter} & \textbf{MSI adapter} \\
\midrule
\multicolumn{3}{@{}l}{\textit{GEO-Bench}} \\
BigEarthNet & $72.95 \pm 0.04$ & $\mathbf{73.81} \pm 0.06$ \\
Brick Kiln & $96.70 \pm 0.33$ & $\mathbf{96.90} \pm 0.07$ \\
EuroSAT & $\mathbf{97.00} \pm 0.21$ & $94.70 \pm 0.28$ \\
ForestNet & $\mathbf{56.40} \pm 0.58$ & $52.60 \pm 0.54$ \\
SA Crop & $38.40 \pm 0.21$ & $\mathbf{40.51} \pm 0.23$ \\
Chesapeake & $\mathbf{76.44} \pm 0.54$ & $75.10 \pm 0.63$ \\
\midrule
\multicolumn{3}{@{}l}{\textit{PANGAEA}} \\
HLS Burn Scars & $81.34 \pm 0.73$ & $\mathbf{83.92} \pm 0.64$ \\
Sen1Floods11 & $79.50 \pm 0.58$ & $\mathbf{89.10} \pm 0.39$ \\
MADOS & $\mathbf{66.99} \pm 3.11$ & $62.92 \pm 1.97$ \\
DynamicEarthNet & $39.15 \pm 2.95$ & $\mathbf{43.15} \pm 1.61$ \\
\bottomrule
\end{tabular*}
\end{minipage}
}]

\noindent\textbf{Adapter choice by input type.} With identical inputs, the RGB adapter leads on four of five native RGB tasks (\cref{tab:adapter-rgb}, left). With the available optical bands, the MSI adapter leads on six of ten multispectral tasks (\cref{tab:adapter-msi}, right), versus four for the RGB adapter using only RGB bands. These benchmarks favor the RGB adapter for native RGB imagery and the MSI adapter for multispectral imagery.

\newpage
\noindent The multispectral comparison changes both the adapter and the input bands. We omit So2Sat, Cashew, and CropTypeMapping because their mean gap does not exceed one sample standard deviation of the higher-scoring adapter. This cutoff is descriptive, not a significance test. Tables report mean $\pm$ sample standard deviation in percent, with higher means in bold.

\clearpage

\clearpage
\begin{figure*}[!b]
\noindent\begin{minipage}{\linewidth}
\centering
\includegraphics[width=0.91\linewidth]{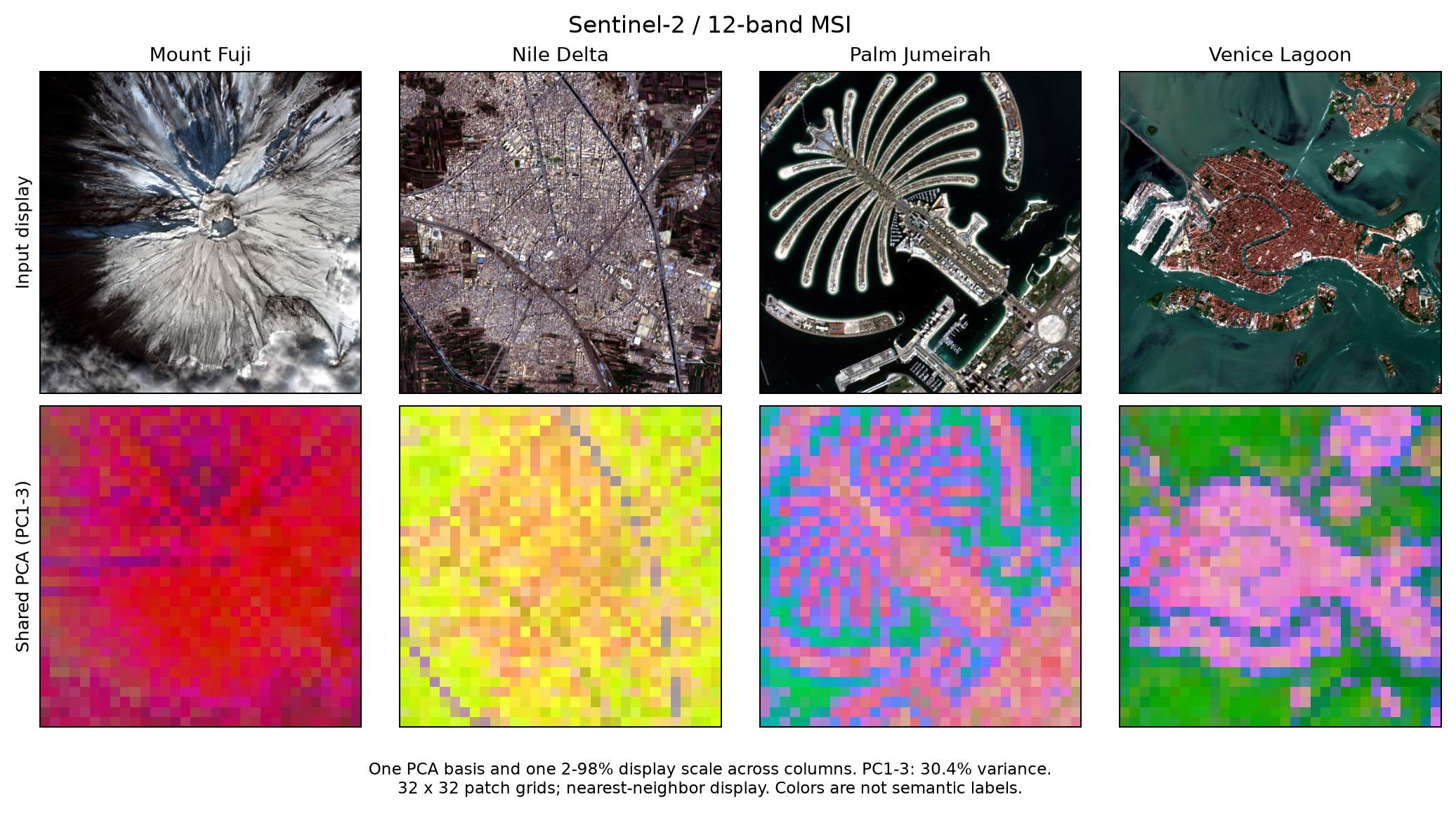}\par\smallskip
\includegraphics[width=0.91\linewidth]{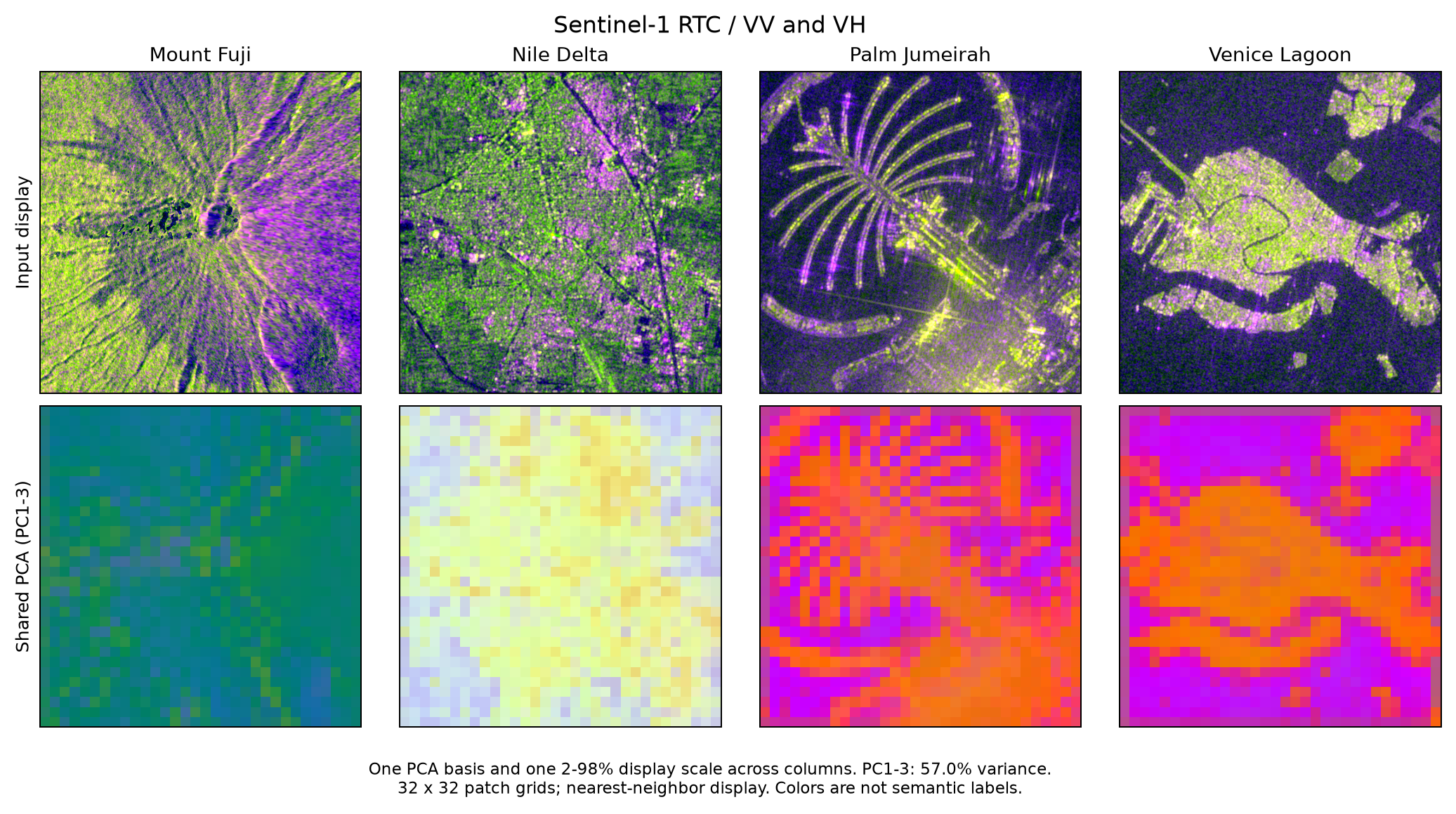}
\captionof{figure}{\textbf{Sentinel-2 and Sentinel-1.} Input previews and shared-PCA feature maps for four sites.}
\label{fig:shared-pca-sentinel}
\end{minipage}
\end{figure*}
\section{Shared PCA of frozen patch features}\label{sec:shared-pca}
\noindent We visualize frozen patch features by mapping the first three PCA coordinates to red, green, and blue. Within each comparison, we use the same PCA basis and display limits across sites or dates. Colors are not semantic labels and cannot be compared across different bases.

\newpage
\noindent\textbf{Sentinel-2 and Sentinel-1.} In \cref{fig:shared-pca-sentinel}, the Sentinel-2 feature maps trace the narrow fronds of Palm Jumeirah and separate Venice from the surrounding lagoon. The Sentinel-1 feature maps retain the radial texture around Mount Fuji and the outline of Palm Jumeirah using VV/VH radar alone. Each sensor uses a separate basis fitted across the four sites.

\clearpage
\begin{figure*}[!b]
\noindent\begin{minipage}{\linewidth}
\centering
\includegraphics[width=\linewidth]{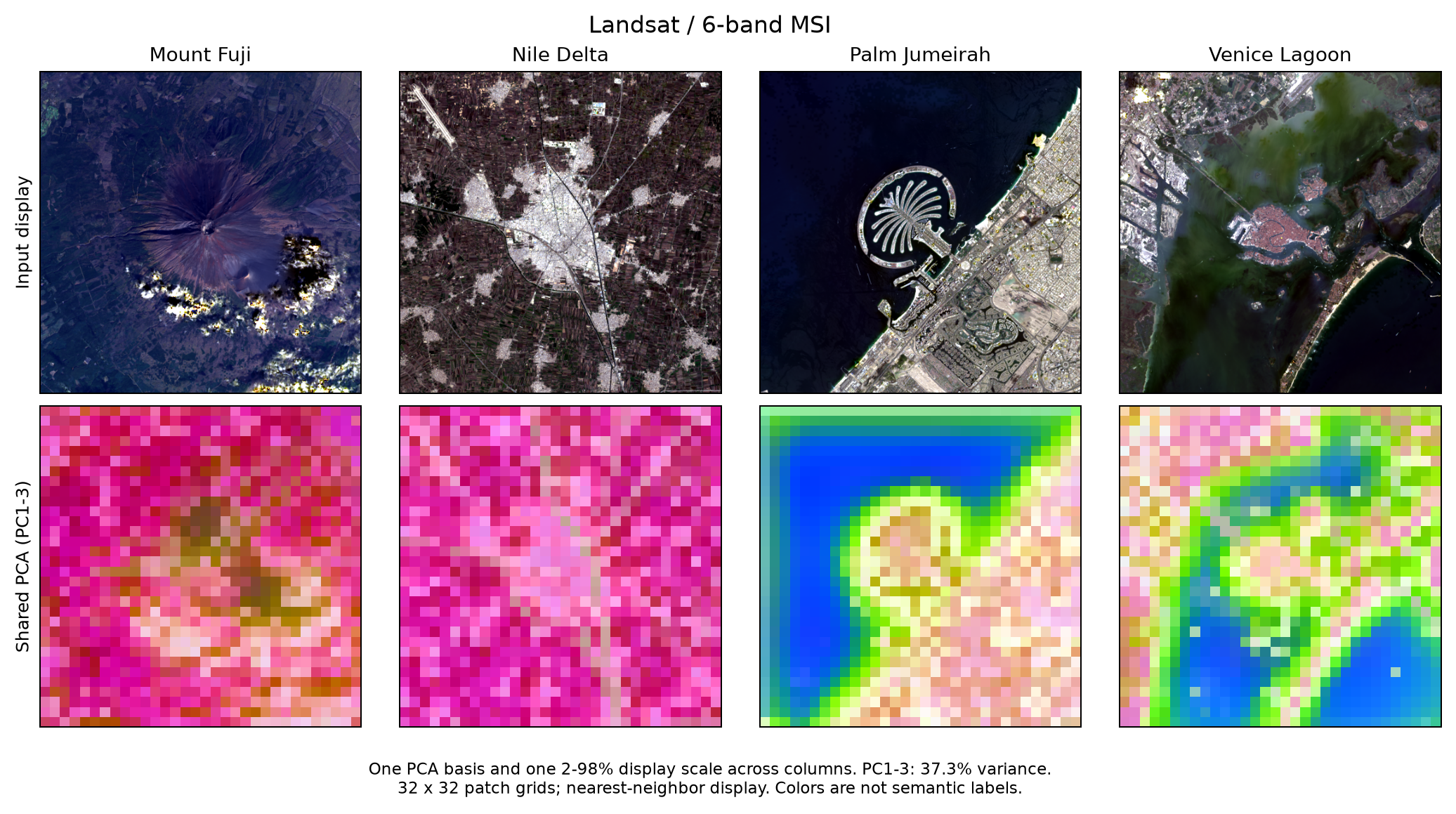}\par\medskip
\includegraphics[width=\linewidth]{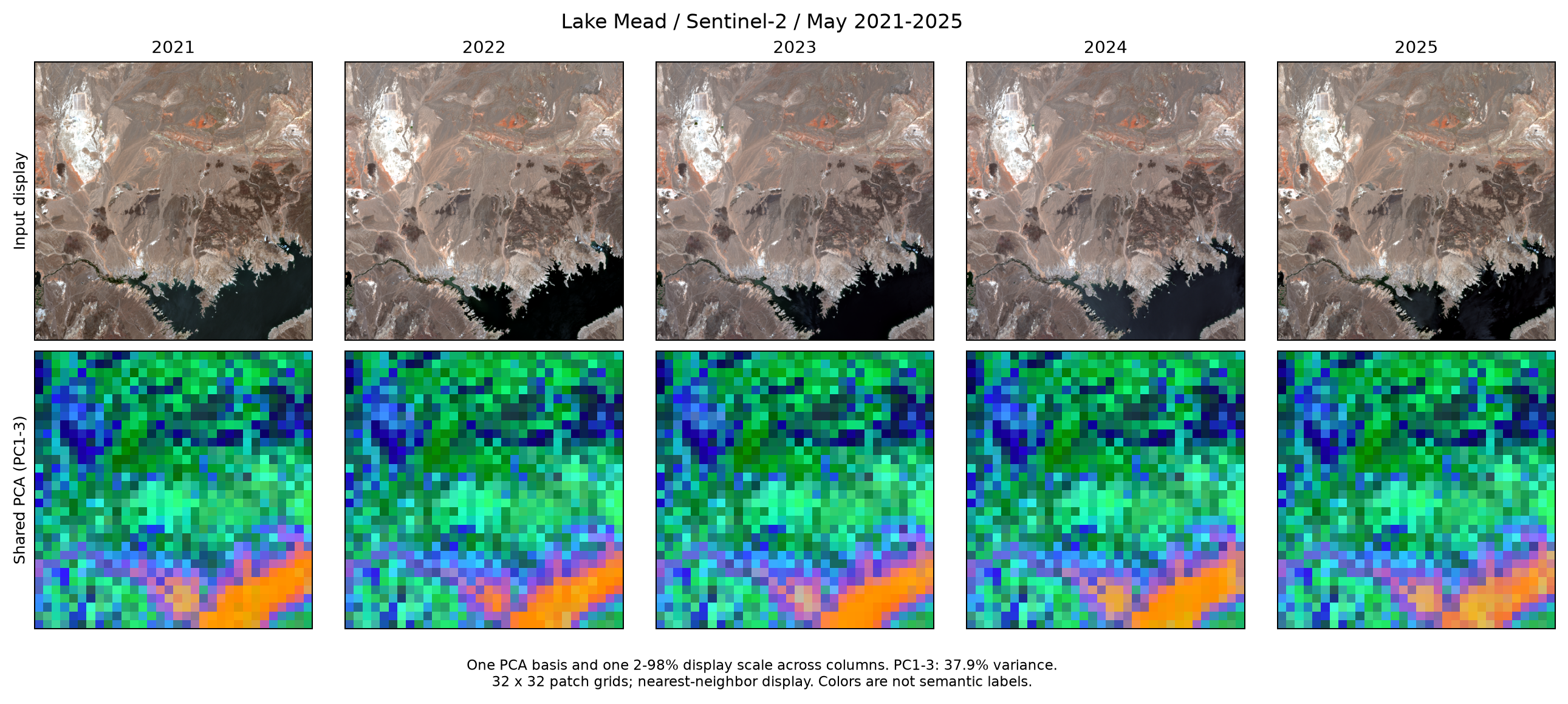}
\captionof{figure}{\textbf{Landsat and Lake Mead.} Four Landsat sites (top) and five May Sentinel-2 acquisitions of Lake Mead (bottom).}
\label{fig:shared-pca-landsat-temporal}
\end{minipage}
\end{figure*}
\noindent\textbf{Landsat.} The six-band Landsat maps (\cref{fig:shared-pca-landsat-temporal}, top) separate water from land at Palm Jumeirah and Venice, even where finer shoreline details are less distinct.

\newpage
\noindent\textbf{Lake Mead.} The panels (\cref{fig:shared-pca-landsat-temporal}, bottom) show the same registered crop in May of each year from 2021 to 2025. The water--land boundary shifts between dates in both the input imagery and the feature maps.

\clearpage
\begin{figure*}[!b]
\noindent\begin{minipage}{\linewidth}
\centering
\includegraphics[width=0.77\linewidth]{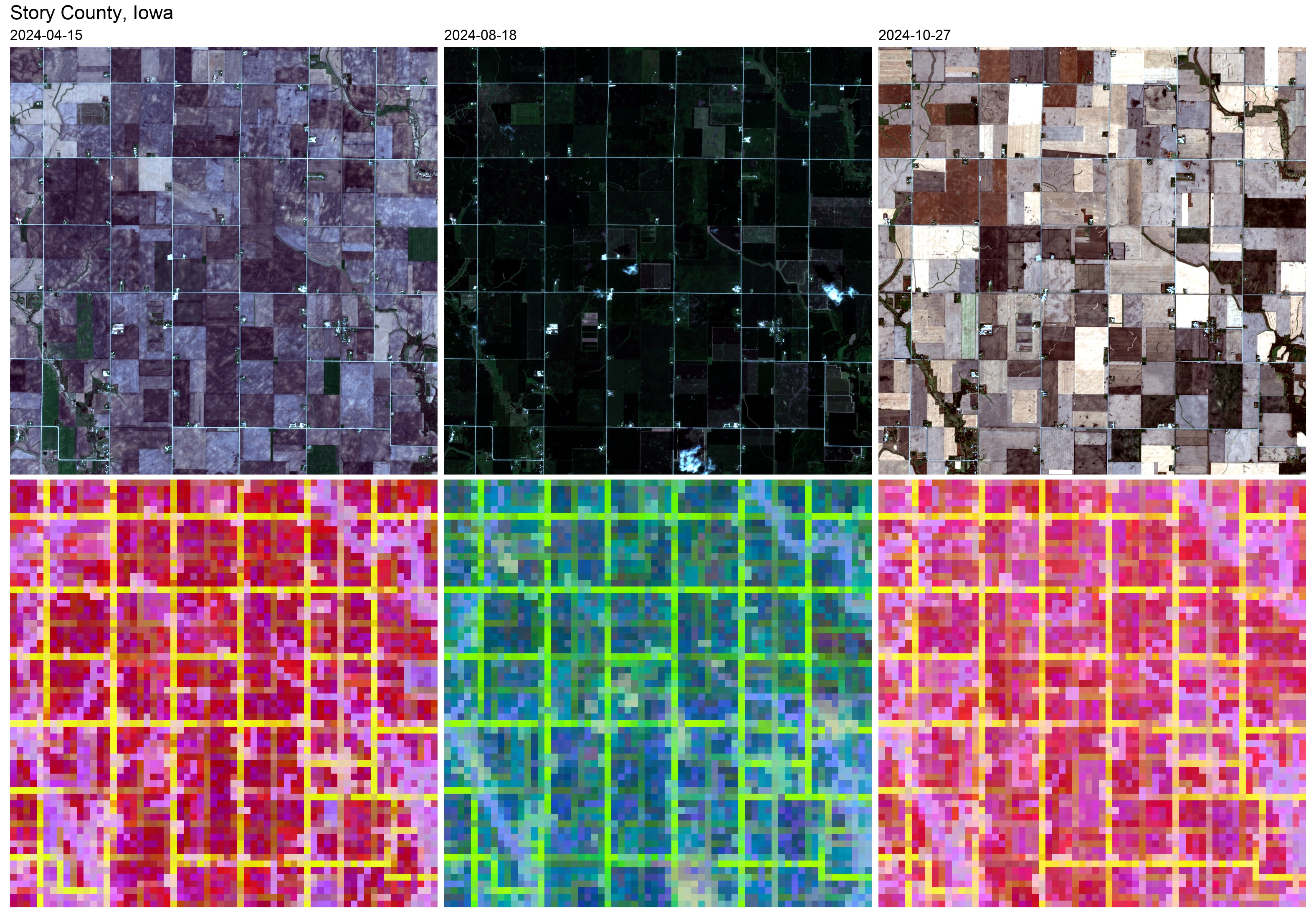}\par\smallskip
\includegraphics[width=0.77\linewidth]{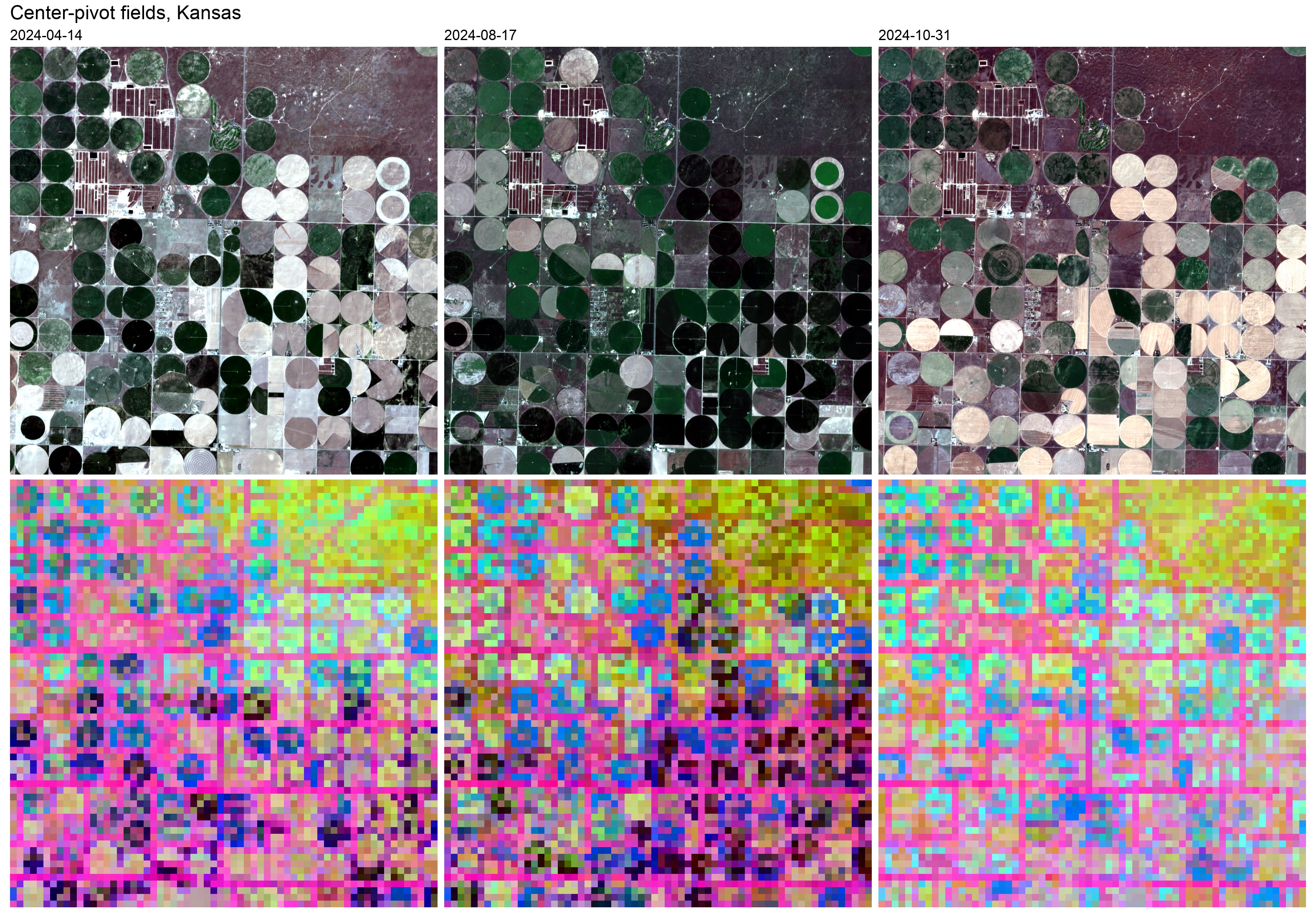}
\captionof{figure}{\textbf{Seasonal farmland.} Sentinel-2 RGB and feature maps in Iowa (15 April, 18 August, 27 October 2024; top) and Kansas (14 April, 17 August, 31 October 2024; bottom).}
\label{fig:shared-pca-farmland}
\end{minipage}
\end{figure*}
\noindent\textbf{Iowa farmland.} In Story County (\cref{fig:shared-pca-farmland}, top), the straight road grid remains visible as feature colors within parcels change from spring through summer to autumn.

\newpage
\noindent\textbf{Kansas farmland.} The circular outlines of center-pivot fields (\cref{fig:shared-pca-farmland}, bottom) persist while colors change within individual fields. Each site shares one PCA basis across its three dates.


\clearpage
{
    \small
    \begin{thebibliography}{86}
\providecommand{\natexlab}[1]{#1}
\providecommand{\url}[1]{\texttt{#1}}
\expandafter\ifx\csname urlstyle\endcsname\relax
  \providecommand{\doi}[1]{doi: #1}\else
  \providecommand{\doi}{doi: \begingroup \urlstyle{rm}\Url}\fi

\bibitem[Assran et~al.(2023)]{ref40}
M. Assran et~al.
\newblock {Self-Supervised Learning from Images with a Joint-Embedding
  Predictive Architecture}.
\newblock In \emph{Proceedings of the IEEE/CVF Conference on Computer Vision
  and Pattern Recognition (CVPR)}, 2023.

\bibitem[Astruc et~al.(2024)Astruc, Gonthier, Mallet, and Landrieu]{ref73}
G. Astruc, N. Gonthier, C. Mallet, and L. Landrieu.
\newblock {OmniSat: Self-Supervised Modality Fusion for Earth Observation}.
\newblock In \emph{Proceedings of the European Conference on Computer Vision
  (ECCV)}, 2024.

\bibitem[Astruc et~al.(2025)Astruc, Gonthier, Mallet, and Landrieu]{ref79}
G. Astruc, N. Gonthier, C. Mallet, and L. Landrieu.
\newblock {AnySat: One Earth Observation Model for Many Resolutions, Scales,
  and Modalities}.
\newblock In \emph{Proceedings of the IEEE/CVF Conference on Computer Vision
  and Pattern Recognition (CVPR)}, 2025.

\bibitem[Ayush et~al.(2021)]{ref44}
K. Ayush et~al.
\newblock {Geography-Aware Self-Supervised Learning}.
\newblock In \emph{Proceedings of the IEEE/CVF International Conference on
  Computer Vision (ICCV)}, 2021.

\bibitem[Ba et~al.(2016)Ba, Kiros, and Hinton]{ref12}
J.~L. Ba, J.~R. Kiros, and G.~E. Hinton.
\newblock {Layer Normalization}.
\newblock \emph{arXiv preprint arXiv:1607.06450}, 2016.

\bibitem[Baevski et~al.(2022)]{ref39}
A. Baevski et~al.
\newblock {data2vec: A General Framework for Self-Supervised Learning in
  Speech, Vision and Language}.
\newblock In \emph{Proceedings of the International Conference on Machine
  Learning (ICML)}, 2022.

\bibitem[Balestriero and LeCun(2025)]{ref5}
R. Balestriero and Y. LeCun.
\newblock {LeJEPA: Provable and Scalable Self-Supervised Learning Without the
  Heuristics}.
\newblock \emph{arXiv preprint arXiv:2511.08544}, 2025.

\bibitem[Bao et~al.(2022)Bao, Dong, Piao, and Wei]{ref36}
H. Bao, L. Dong, S. Piao, and F. Wei.
\newblock {BEiT: BERT Pre-Training of Image Transformers}.
\newblock In \emph{International Conference on Learning Representations
  (ICLR)}, 2022.

\bibitem[Bardes et~al.(2022)Bardes, Ponce, and LeCun]{ref42}
A. Bardes, J. Ponce, and Y. LeCun.
\newblock {VICReg: Variance-Invariance-Covariance Regularization for
  Self-Supervised Learning}.
\newblock In \emph{International Conference on Learning Representations
  (ICLR)}, 2022.

\bibitem[Bastani et~al.(2023)Bastani, Wolters, Gupta, Ferdinando, and
  Kembhavi]{ref51}
F. Bastani, P. Wolters, R. Gupta, J. Ferdinando, and A. Kembhavi.
\newblock {SatlasPretrain: A Large-Scale Dataset for Remote Sensing Image
  Understanding}.
\newblock In \emph{Proceedings of the IEEE/CVF International Conference on
  Computer Vision (ICCV)}, 2023.

\bibitem[Blumenstiel et~al.(2025)]{ref17}
B. Blumenstiel et~al.
\newblock {TerraMesh: A Planetary Mosaic of Multimodal Earth Observation Data}.
\newblock In \emph{Proceedings of the IEEE/CVF Conference on Computer Vision
  and Pattern Recognition Workshops (CVPRW)}, 2025.

\bibitem[Bountos et~al.(2025)Bountos, Ouaknine, Papoutsis, and Rolnick]{ref78}
N.~I. Bountos, A. Ouaknine, I. Papoutsis, and D. Rolnick.
\newblock {FoMo: Multi-Modal, Multi-Scale and Multi-Task Remote Sensing
  Foundation Models for Forest Monitoring}.
\newblock In \emph{Proceedings of the AAAI Conference on Artificial
  Intelligence (AAAI)}, 2025.

\bibitem[Bourcier et~al.(2024)Bourcier, Dashyan, Alahari, and Chanussot]{ref72}
J. Bourcier, G. Dashyan, K. Alahari, and J. Chanussot.
\newblock {Learning Representations of Satellite Images From Metadata
  Supervision}.
\newblock In \emph{Proceedings of the European Conference on Computer Vision
  (ECCV)}, 2024.

\bibitem[Braham et~al.(2026)]{ref67}
N.~A.~A. Braham et~al.
\newblock {SpectralEarth-FM: Bringing Hyperspectral Imagery into Multimodal
  Earth Observation Pretraining}.
\newblock \emph{arXiv preprint arXiv:2605.21075}, 2026.

\bibitem[Burgert et~al.(2026)Burgert, Hackel, Rota, and Demir]{ref77}
T. Burgert, L. Hackel, P. Rota, and B. Demir.
\newblock {Rank-based Geographical Regularization: Revisiting Contrastive
  Self-Supervised Learning for Multispectral Remote Sensing Imagery}.
\newblock In \emph{Proceedings of the IEEE/CVF Winter Conference on
  Applications of Computer Vision (WACV)}, 2026.

\bibitem[Caron et~al.(2020)]{ref16}
M. Caron et~al.
\newblock {Unsupervised Learning of Visual Features by Contrasting Cluster
  Assignments}.
\newblock In \emph{Advances in Neural Information Processing Systems
  (NeurIPS)}, 2020.

\bibitem[Caron et~al.(2021)]{ref1}
M. Caron et~al.
\newblock {Emerging Properties in Self-Supervised Vision Transformers}.
\newblock In \emph{Proceedings of the IEEE/CVF International Conference on
  Computer Vision (ICCV)}, 2021.

\bibitem[Chen et~al.(2020)Chen, Kornblith, Norouzi, and Hinton]{ref31}
T. Chen, S. Kornblith, M. Norouzi, and G. Hinton.
\newblock {A Simple Framework for Contrastive Learning of Visual
  Representations}.
\newblock In \emph{Proceedings of the International Conference on Machine
  Learning (ICML)}, 2020.

\bibitem[Chen and He(2021)]{ref33}
X. Chen and K. He.
\newblock {Exploring Simple Siamese Representation Learning}.
\newblock In \emph{Proceedings of the IEEE/CVF Conference on Computer Vision
  and Pattern Recognition (CVPR)}, 2021.

\bibitem[Cheng et~al.(2016)Cheng, Zhou, and Han]{ref22}
G. Cheng, P. Zhou, and J. Han.
\newblock {Learning Rotation-Invariant Convolutional Neural Networks for Object
  Detection in VHR Optical Remote Sensing Images}.
\newblock \emph{IEEE Transactions on Geoscience and Remote Sensing},
  54:\penalty0 7405--7415, 2016.

\bibitem[Cong et~al.(2022)]{ref45}
Y. Cong et~al.
\newblock {SatMAE: Pre-training Transformers for Temporal and Multi-Spectral
  Satellite Imagery}.
\newblock In \emph{Advances in Neural Information Processing Systems
  (NeurIPS)}, 2022.

\bibitem[Danish et~al.(2026)]{ref66}
M.~S. Danish et~al.
\newblock {TerraFM: A Scalable Foundation Model for Unified Multisensor Earth
  Observation}.
\newblock In \emph{International Conference on Learning Representations
  (ICLR)}, 2026.

\bibitem[Deng et~al.(2009)]{ref18}
J. Deng et~al.
\newblock {ImageNet: A Large-Scale Hierarchical Image Database}.
\newblock In \emph{Proceedings of the IEEE/CVF Conference on Computer Vision
  and Pattern Recognition (CVPR)}, pages 248--255, 2009.

\bibitem[Do et~al.(2025)Do, Han, Lai, Phan, and Xiang]{ref81}
M.~K. Do, K. Han, P. Lai, K.~T. Phan, and W. Xiang.
\newblock {RobSense: A Robust Multi-modal Foundation Model for Remote Sensing
  with Static, Temporal, and Incomplete Data Adaptability}.
\newblock In \emph{Proceedings of the IEEE/CVF Conference on Computer Vision
  and Pattern Recognition (CVPR)}, 2025.

\bibitem[Dosovitskiy et~al.(2021)]{ref6}
A. Dosovitskiy et~al.
\newblock {An Image Is Worth 16x16 Words: Transformers for Image Recognition at
  Scale}.
\newblock In \emph{International Conference on Learning Representations
  (ICLR)}, 2021.

\bibitem[{Esri}()]{esriWorldImagery}
{Esri}.
\newblock {Esri World Imagery}.
\newblock
  {\urlstyle{same}\url{https://www.arcgis.com/home/item.html?id=10df2279f9684e4a9f6a7f08febac2a9}}.

\bibitem[Forgaard et~al.(2026)]{ref62}
T. Forgaard et~al.
\newblock {THOR: A Versatile Foundation Model for Earth Observation Climate and
  Society Applications}.
\newblock In \emph{Proceedings of the IEEE/CVF Conference on Computer Vision
  and Pattern Recognition Workshops (CVPRW)}, 2026.

\bibitem[Fuller et~al.(2023)Fuller, Millard, and Green]{ref29}
A. Fuller, K. Millard, and J.~R. Green.
\newblock {CROMA: Remote Sensing Representations with Contrastive Radar-Optical
  Masked Autoencoders}.
\newblock In \emph{Advances in Neural Information Processing Systems
  (NeurIPS)}, 2023.

\bibitem[Gard{\`e}s et~al.(2026)Gard{\`e}s, Yi, Ahuja, Moutakanni, Vo,
  Bojanowski, Pernice, Landrieu, and Couprie]{ref88}
Elouan Gard{\`e}s, Seung~Eun Yi, Kartik Ahuja, Th{\'e}o Moutakanni, Huy~V. Vo,
  Piotr Bojanowski, Wolfgang~M. Pernice, Lo{\"i}c Landrieu, and Camille
  Couprie.
\newblock {Who Needs Labels? Adapting Vision Foundation Models With the
  Metadata You Already Have}.
\newblock \emph{arXiv preprint arXiv:2606.05107}, 2026.

\bibitem[Grill et~al.(2020)]{ref32}
J.-B. Grill et~al.
\newblock {Bootstrap Your Own Latent: A New Approach to Self-Supervised
  Learning}.
\newblock In \emph{Advances in Neural Information Processing Systems
  (NeurIPS)}, 2020.

\bibitem[Guo et~al.(2024)]{ref84}
X. Guo et~al.
\newblock {SkySense: A Multi-Modal Remote Sensing Foundation Model Towards
  Universal Interpretation for Earth Observation Imagery}.
\newblock In \emph{Proceedings of the IEEE/CVF Conference on Computer Vision
  and Pattern Recognition (CVPR)}, 2024.

\bibitem[Han et~al.(2024)Han, Zhang, Shi, and Reichstein]{ref82}
B. Han, S. Zhang, X. Shi, and M. Reichstein.
\newblock {Bridging Remote Sensors with Multisensor Geospatial Foundation
  Models}.
\newblock In \emph{Proceedings of the IEEE/CVF Conference on Computer Vision
  and Pattern Recognition (CVPR)}, 2024.

\bibitem[He et~al.(2016)He, Zhang, Ren, and Sun]{ref26}
K. He, X. Zhang, S. Ren, and J. Sun.
\newblock {Deep Residual Learning for Image Recognition}.
\newblock In \emph{Proceedings of the IEEE/CVF Conference on Computer Vision
  and Pattern Recognition (CVPR)}, 2016.

\bibitem[He et~al.(2020)He, Fan, Wu, Xie, and Girshick]{ref27}
K. He, H. Fan, Y. Wu, S. Xie, and R. Girshick.
\newblock {Momentum Contrast for Unsupervised Visual Representation Learning}.
\newblock In \emph{Proceedings of the IEEE/CVF Conference on Computer Vision
  and Pattern Recognition (CVPR)}, 2020.

\bibitem[He et~al.(2022)]{ref37}
K. He et~al.
\newblock {Masked Autoencoders Are Scalable Vision Learners}.
\newblock In \emph{Proceedings of the IEEE/CVF Conference on Computer Vision
  and Pattern Recognition (CVPR)}, 2022.

\bibitem[Houdré et~al.(2026)]{ref59}
N. Houdré et~al.
\newblock {RAMEN: Resolution-Adjustable Multimodal Encoder for Earth
  Observation}.
\newblock In \emph{Proceedings of the IEEE/CVF Conference on Computer Vision
  and Pattern Recognition (CVPR)}, 2026.

\bibitem[Hu et~al.(2025{\natexlab{a}})]{ref69}
H. Hu et~al.
\newblock {RingMo-Agent: A Unified Remote Sensing Foundation Model for
  Multi-Platform and Multi-Modal Reasoning}.
\newblock \emph{arXiv preprint arXiv:2507.20776}, 2025{\natexlab{a}}.

\bibitem[Hu et~al.(2025{\natexlab{b}})]{ref74}
H. Hu et~al.
\newblock {RS-vHeat: Heat Conduction Guided Efficient Remote Sensing Foundation
  Model}.
\newblock In \emph{Proceedings of the IEEE/CVF International Conference on
  Computer Vision (ICCV)}, 2025{\natexlab{b}}.

\bibitem[Huynh et~al.(2024)]{ref71}
A.~V. Huynh et~al.
\newblock {Contrastive Ground-Level Image and Remote Sensing Pre-training
  Improves Representation Learning for Natural World Imagery}.
\newblock In \emph{Proceedings of the European Conference on Computer Vision
  (ECCV)}, 2024.

\bibitem[Jakubik et~al.(2025)]{ref20}
J. Jakubik et~al.
\newblock {TerraMind: Large-Scale Generative Multimodality for Earth
  Observation}.
\newblock In \emph{Proceedings of the IEEE/CVF International Conference on
  Computer Vision (ICCV)}, 2025.

\bibitem[Klemmer et~al.(2025)]{ref54}
K. Klemmer et~al.
\newblock {SatCLIP: Global, General-Purpose Location Embeddings with Satellite
  Imagery}.
\newblock In \emph{Proceedings of the AAAI Conference on Artificial
  Intelligence (AAAI)}, 2025.

\bibitem[Labatie et~al.(2026)Labatie, Vaccaro, Lardiere, Garioud, and
  Gonthier]{ref76}
A. Labatie, M. Vaccaro, N. Lardiere, A. Garioud, and N. Gonthier.
\newblock {MAESTRO: Masked AutoEncoders for Multimodal, Multitemporal, and
  Multispectral Earth Observation Data}.
\newblock In \emph{Proceedings of the IEEE/CVF Winter Conference on
  Applications of Computer Vision (WACV)}, 2026.

\bibitem[Lacoste et~al.(2023)]{ref8}
A. Lacoste et~al.
\newblock {GEO-Bench: Toward Foundation Models for Earth Monitoring}.
\newblock In \emph{Advances in Neural Information Processing Systems (NeurIPS),
  Datasets and Benchmarks Track}, 2023.

\bibitem[Li et~al.(2025)]{ref80}
J. Li et~al.
\newblock {HyperFree: A Channel-adaptive and Tuning-free Foundation Model for
  Hyperspectral Remote Sensing Imagery}.
\newblock In \emph{Proceedings of the IEEE/CVF Conference on Computer Vision
  and Pattern Recognition (CVPR)}, 2025.

\bibitem[Li et~al.(2024{\natexlab{a}})]{ref68}
W. Li et~al.
\newblock {SARATR-X: Toward Building a Foundation Model for SAR Target
  Recognition}.
\newblock \emph{arXiv preprint arXiv:2405.09365}, 2024{\natexlab{a}}.

\bibitem[Li et~al.(2024{\natexlab{b}})Li, Hong, and Chanussot]{ref83}
X. Li, D. Hong, and J. Chanussot.
\newblock {S2MAE: A Spatial-Spectral Pretraining Foundation Model for Spectral
  Remote Sensing Data}.
\newblock In \emph{Proceedings of the IEEE/CVF Conference on Computer Vision
  and Pattern Recognition (CVPR)}, 2024{\natexlab{b}}.

\bibitem[Li et~al.(2026)Li, Li, and Hong]{ref60}
X. Li, C. Li, and D. Hong.
\newblock {Any-Optical-Model: A Universal Foundation Model for Optical Remote
  Sensing}.
\newblock In \emph{Proceedings of the AAAI Conference on Artificial
  Intelligence (AAAI)}, 2026.

\bibitem[Li et~al.(2024{\natexlab{c}})]{ref70}
Z. Li et~al.
\newblock {Masked Angle-Aware Autoencoder for Remote Sensing Images}.
\newblock In \emph{Proceedings of the European Conference on Computer Vision
  (ECCV)}, 2024{\natexlab{c}}.

\bibitem[Liu and Nocedal(1989)]{ref25}
D.~C. Liu and J. Nocedal.
\newblock {On the Limited Memory BFGS Method for Large Scale Optimization}.
\newblock \emph{Mathematical Programming}, 45:\penalty0 503--528, 1989.

\bibitem[Liu et~al.(2024)]{ref53}
F. Liu et~al.
\newblock {RemoteCLIP: A Vision Language Foundation Model for Remote Sensing}.
\newblock \emph{IEEE Transactions on Geoscience and Remote Sensing}, 2024.

\bibitem[Loshchilov and Hutter(2019)]{ref19}
I. Loshchilov and F. Hutter.
\newblock {Decoupled Weight Decay Regularization}.
\newblock In \emph{International Conference on Learning Representations
  (ICLR)}, 2019.

\bibitem[Marsocci et~al.(2024)]{ref85}
V. Marsocci et~al.
\newblock {PANGAEA: A Global and Inclusive Benchmark for Geospatial Foundation
  Models}.
\newblock \emph{arXiv preprint arXiv:2412.04204}, 2024.

\bibitem[Mañas et~al.(2021)]{ref43}
O. Mañas et~al.
\newblock {Seasonal Contrast: Unsupervised Pre-Training from Uncurated Remote
  Sensing Data}.
\newblock In \emph{Proceedings of the IEEE/CVF International Conference on
  Computer Vision (ICCV)}, 2021.

\bibitem[Mur-Labadia et~al.(2026)]{ref4}
L. Mur-Labadia et~al.
\newblock {V-JEPA 2.1: Unlocking Dense Features in Video Self-Supervised
  Learning}.
\newblock \emph{arXiv preprint arXiv:2603.14482}, 2026.

\bibitem[Nedungadi et~al.(2024)]{ref49}
V. Nedungadi et~al.
\newblock {MMEarth: Exploring Multi-Modal Pretext Tasks for Geospatial
  Representation Learning}.
\newblock In \emph{Proceedings of the European Conference on Computer Vision
  (ECCV)}, 2024.

\bibitem[Noman et~al.(2024)]{ref48}
M. Noman et~al.
\newblock {Rethinking Transformers Pre-training for Multi-Spectral Satellite
  Imagery}.
\newblock In \emph{Proceedings of the IEEE/CVF Conference on Computer Vision
  and Pattern Recognition (CVPR)}, 2024.

\bibitem[{OlmoEarth Team}(2026)]{ref23}
{OlmoEarth Team}.
\newblock {OlmoEarth} v1.3 embeddings.
\newblock Technical report, Allen Institute for AI, 2026.

\bibitem[Oquab et~al.(2024)]{ref2}
M. Oquab et~al.
\newblock {DINOv2: Learning Robust Visual Features without Supervision}.
\newblock \emph{Transactions on Machine Learning Research (TMLR)}, 2024.

\bibitem[Puriy et~al.(2026)Puriy, Jakubik, Blumenstiel, and Schindler]{ref65}
N. Puriy, J. Jakubik, B. Blumenstiel, and K. Schindler.
\newblock {TerraFlow: Multimodal, Multitemporal Representation Learning for
  Earth Observation}.
\newblock \emph{arXiv preprint arXiv:2603.12762}, 2026.

\bibitem[Radford et~al.(2021)]{ref52}
A. Radford et~al.
\newblock {Learning Transferable Visual Models From Natural Language
  Supervision}.
\newblock In \emph{Proceedings of the International Conference on Machine
  Learning (ICML)}, 2021.

\bibitem[Ranftl et~al.(2021)Ranftl, Bochkovskiy, and Koltun]{ref9}
R. Ranftl, A. Bochkovskiy, and V. Koltun.
\newblock {Vision Transformers for Dense Prediction}.
\newblock In \emph{Proceedings of the IEEE/CVF International Conference on
  Computer Vision (ICCV)}, 2021.

\bibitem[Reed et~al.(2023)]{ref47}
C.~J. Reed et~al.
\newblock {Scale-MAE: A Scale-Aware Masked Autoencoder for Multiscale
  Geospatial Representation Learning}.
\newblock In \emph{Proceedings of the IEEE/CVF International Conference on
  Computer Vision (ICCV)}, 2023.

\bibitem[Robinson and Corley(2026)]{ref24}
Caleb Robinson and Isaac Corley.
\newblock Similar but different: A benchmark for measuring whether models
  actually use multispectral bands.
\newblock GeoSpatial ML Blog,
  \url{https://geospatialml.com/posts/similar-but-different/}, 2026.

\bibitem[Rodriguez et~al.(2026)]{ref64}
J.~L. Rodriguez et~al.
\newblock {FLORO: A Multimodal Geospatial Foundation Model for Ecological
  Remote Sensing Across Sensors and Scales}.
\newblock \emph{arXiv preprint arXiv:2605.28174}, 2026.

\bibitem[Sablayrolles et~al.(2019)Sablayrolles, Douze, Schmid, and
  Jégou]{ref58}
A. Sablayrolles, M. Douze, C. Schmid, and H. Jégou.
\newblock {Spreading Vectors for Similarity Search}.
\newblock In \emph{International Conference on Learning Representations
  (ICLR)}, 2019.

\bibitem[Sainte Fare~Garnot and Landrieu(2020)]{ref87}
V. Sainte Fare~Garnot and L. Landrieu.
\newblock {Lightweight Temporal Self-Attention for Classifying Satellite Image
  Time Series}.
\newblock \emph{arXiv preprint arXiv:2007.00586}, 2020.

\bibitem[Schmitt et~al.(2019)Schmitt, Hughes, Qiu, and Zhu]{ref50}
M. Schmitt, L.~H. Hughes, C. Qiu, and X.~X. Zhu.
\newblock {SEN12MS: A Curated Dataset of Georeferenced Multi-Spectral
  Sentinel-1/2 Imagery for Deep Learning and Data Fusion}.
\newblock \emph{ISPRS Annals of the Photogrammetry, Remote Sensing and Spatial
  Information Sciences}, 2019.

\bibitem[Siméoni et~al.(2025)]{ref10}
O. Siméoni et~al.
\newblock {DINOv3}.
\newblock \emph{arXiv preprint arXiv:2508.10104}, 2025.

\bibitem[Snell et~al.(2017)Snell, Swersky, and Zemel]{ref56}
J. Snell, K. Swersky, and R.~S. Zemel.
\newblock {Prototypical Networks for Few-shot Learning}.
\newblock In \emph{Advances in Neural Information Processing Systems
  (NeurIPS)}, 2017.

\bibitem[Su et~al.(2024)]{ref15}
J. Su et~al.
\newblock {RoFormer: Enhanced Transformer with Rotary Position Embedding}.
\newblock \emph{Neurocomputing}, 568, 2024.

\bibitem[Szwarcman et~al.(2024)]{ref21}
D. Szwarcman et~al.
\newblock {Prithvi-EO-2.0: A Versatile Multi-Temporal Foundation Model for
  Earth Observation Applications}.
\newblock \emph{arXiv preprint arXiv:2412.02732}, 2024.

\bibitem[Tseng et~al.(2023)]{ref46}
G. Tseng et~al.
\newblock {Lightweight, Pre-trained Transformers for Remote Sensing
  Timeseries}.
\newblock \emph{arXiv preprint arXiv:2304.14065}, 2023.

\bibitem[Tseng et~al.(2025)]{ref75}
G. Tseng et~al.
\newblock {Galileo: Learning Global \& Local Features of Many Remote Sensing
  Modalities}.
\newblock In \emph{Proceedings of the International Conference on Machine
  Learning (ICML)}, 2025.

\newpage
\bibitem[van~den Oord et~al.(2018)van~den Oord, Li, and Vinyals]{ref57}
A. van~den Oord, Y. Li, and O. Vinyals.
\newblock {Representation Learning with Contrastive Predictive Coding}.
\newblock \emph{arXiv preprint arXiv:1807.03748}, 2018.

\bibitem[Vinyals et~al.(2016)]{ref55}
O. Vinyals et~al.
\newblock {Matching Networks for One Shot Learning}.
\newblock In \emph{Advances in Neural Information Processing Systems
  (NeurIPS)}, 2016.

\bibitem[Waldmann et~al.(2025)]{ref30}
L. Waldmann et~al.
\newblock {Panopticon: Advancing Any-Sensor Foundation Models for Earth
  Observation}.
\newblock In \emph{Proceedings of the IEEE/CVF Conference on Computer Vision
  and Pattern Recognition (CVPR)}, pages 2204--2214, 2025.

\bibitem[Wang et~al.(2021)]{ref34}
X. Wang et~al.
\newblock {Dense Contrastive Learning for Self-Supervised Visual Pre-Training}.
\newblock In \emph{Proceedings of the IEEE/CVF Conference on Computer Vision
  and Pattern Recognition (CVPR)}, 2021.

\bibitem[Wang et~al.(2023)]{ref28}
Y. Wang et~al.
\newblock {SSL4EO-S12: A Large-Scale Multi-Modal, Multi-Temporal Dataset for
  Self-Supervised Learning in Earth Observation}.
\newblock \emph{IEEE Geoscience and Remote Sensing Magazine}, 2023.

\bibitem[Xiao et~al.(2018)Xiao, Liu, Zhou, Jiang, and Sun]{ref86}
T. Xiao, Y. Liu, B. Zhou, Y. Jiang, and J. Sun.
\newblock {Unified Perceptual Parsing for Scene Understanding}.
\newblock In \emph{Proceedings of the European Conference on Computer Vision
  (ECCV)}, 2018.

\bibitem[Xie et~al.(2021)]{ref35}
Z. Xie et~al.
\newblock {Propagate Yourself: Exploring Pixel-Level Consistency for
  Unsupervised Visual Representation Learning}.
\newblock In \emph{Proceedings of the IEEE/CVF Conference on Computer Vision
  and Pattern Recognition (CVPR)}, 2021.

\bibitem[Xie et~al.(2022)]{ref38}
Z. Xie et~al.
\newblock {SimMIM: A Simple Framework for Masked Image Modeling}.
\newblock In \emph{Proceedings of the IEEE/CVF Conference on Computer Vision
  and Pattern Recognition (CVPR)}, 2022.

\bibitem[Xiong et~al.(2024)]{ref7}
Z. Xiong et~al.
\newblock {Neural Plasticity-Inspired Multimodal Foundation Model for Earth
  Observation}.
\newblock \emph{arXiv preprint arXiv:2403.15356}, 2024.

\bibitem[Yang et~al.(2026)]{ref61}
R. Yang et~al.
\newblock {MaRS: A Multi-modality Very-high-resolution Remote Sensing
  Foundation Model with Cross-Granularity Meta-Modality Learning}.
\newblock In \emph{Proceedings of the AAAI Conference on Artificial
  Intelligence (AAAI)}, 2026.

\bibitem[Zbontar et~al.(2021)]{ref41}
J. Zbontar et~al.
\newblock {Barlow Twins: Self-Supervised Learning via Redundancy Reduction}.
\newblock In \emph{Proceedings of the International Conference on Machine
  Learning (ICML)}, 2021.

\bibitem[Zhang et~al.(2026)]{ref63}
X. Zhang et~al.
\newblock {SIGMAE: A Spectral-Index-Guided Foundation Model for Multispectral
  Remote Sensing}.
\newblock \emph{arXiv preprint arXiv:2603.07463}, 2026.

\bibitem[Zhou et~al.(2022)]{ref3}
J. Zhou et~al.
\newblock {iBOT: Image BERT Pre-Training with Online Tokenizer}.
\newblock In \emph{International Conference on Learning Representations
  (ICLR)}, 2022.

\end{thebibliography}

}
\end{document}